\pdfoutput=1
\documentclass[12pt]{article}
\usepackage{natbib}
\usepackage{geometry}
\usepackage{marvosym}
\usepackage{hyperref}
\usepackage{setspace}
\usepackage{amsmath}
\usepackage{graphicx}
\usepackage{booktabs}
\usepackage[font=bf]{caption}
\usepackage{titlesec}
\usepackage{amssymb}
\usepackage{tikz}
\usetikzlibrary{arrows.meta,positioning}

\hypersetup{hidelinks}

\makeatletter
\renewcommand*{\@fnsymbol}[1]{%
  \ensuremath{%
    \ifcase#1\or
      \mathsection\or  %
      \Letter \or     %
      *\or            %
      \dagger\or      %
      \mathparagraph\or %
      \|\or           %
      **\or           %
      \dagger\dagger\or %
      \ddagger\ddagger  %
    \else\@ctrerr\fi}%
}
\makeatother

 \titleformat{\section}[hang]{\normalfont\centering\bfseries}{\thesection.}{10pt}{}{}
\titleformat{\subsection}[hang]{\itshape}{\thesubsection.}{10pt}{}{}
\titlespacing{\subsection}{0pt}{*1}{1pt}
\titlespacing{\subsubsection}{0pt}{*1}{1pt}

\begin{document}

\title{\textbf{Financial Versus Industry Comparables:} \\ \textbf{Evidence from Deep Learning and AI} \vspace{24pt}}
\author{ {\normalsize \MakeUppercase{Jiannan Jiang}} \and  \normalsize \selectfont TRAVIS L. JOHNSON\,\textsuperscript{\Letter} \and \normalsize DONAL O'COFAIGH\thanks{All three authors are at The University of Texas at Austin. Jiang is in the Department of Economics,  Johnson and O'Cofaigh are in the McCombs School of Business. We thank seminar participants at University of St. Gallen and The University of Texas at Austin for their helpful comments. This research was supported by funding from Quent Capital, the Langston Wealth Management Center, and the AIM Investment Center.} \vspace{18pt}}
\date{\normalsize November 2026 \\ \vspace{10pt}}
\maketitle
\begingroup
\renewcommand{\thefootnote}{\Letter}
\footnotetext{\href{mailto:travis.johnson@mccombs.utexas.edu}{travis.johnson@mccombs.utexas.edu}. 2110 Speedway Stop B6600, Austin TX, 78751.}
\endgroup

\begin{abstract}
    \noindent Identifying comparable firms for relative valuation using \textit{financial} similarity rather than \textit{industry} similarity increases out-of-sample $R^2$ for valuation multiples from below 33\% to 69\%.  We devise a transformer-based deep learning model, \textsc{Forma-Comps}, and train it to predict similarity in valuation ratios given a pair of quarterly histories for 78 financial statement items and industry indicators. \textsc{Forma-Comps} outperforms other machine learning approaches using the same features; previous academic approaches to identifying comps; text-based similarity measures; and frontier large language models. \textsc{Forma-Comps} chooses same-industry comps only 11\% of the time, and \textit{increases} its out-of-sample $R^2$ by 0.3pp when forced to ignore industry.
\end{abstract}

\clearpage

\setstretch{1.75}

\section{Introduction}
Valuing an enterprise or project using market multiples of comparable publicly traded firms, known as ``relative valuation,'' is appealing because it leverages markets' ability to aggregate forward-looking information. Furthermore, unlike valuation using net present value (NPV), relative valuation does not require projections of future cash flows or assumptions about the correct discount rate. Finance professionals agree, with surveys indicating 92.8\% of surveyed CFA charterholders use relative valuation, more than any other approach \citep{pinto2019equity}. 

The primary limitation of relative valuation is that it requires the identification of comparable firms (``comps''). The standard approach in textbooks \citep{damodaran2012investment,koller2025valuation} and practice is to hand-pick comps from the same industry based on heuristic criteria and human judgement. Focusing on industry peers makes the process feasible for analysts by narrowing all public firms to a manageable subset, and reflects a common intuition that firm-specific multiples are substantively explained by cross-industry differences.

In this paper, we demonstrate that selecting comps based on the similarity of their financial statements, regardless of industry, is far more effective than selecting within industry. Across 2010--2025, averaging multiples of financially comparable firms identified by machine learning models trained from scratch on strictly prior data from separate firms predicts cross-firm variation in multiples with a 65--69\% out-of-sample (``OOS'') $R^2$, compared to only 15--33\% from within-industry heuristics. Unconstrained, only 4--11\% of the comps non-linear financial similarity models choose are in the same GICS industry (level 3); constraining them to choose only comps in the same industry worsens performance by 18--20pp. Forcing them to ignore industry has almost no impact on performance.

While the success of cross-industry comps is contrary to standard practice, it is natural given asset pricing models' prediction that multiples are determined by the expected growth of fundamentals and the discount rates applied to them \citep{campbell1988stock}. Empirically, both vary widely within industry as a function of firm characteristics such as profitability, investment, leverage, financial constraints, brand value, and other attributes that can be measured directly or inferred from financial statements.\footnote{See \cite{pastor2003stock, whited2006financial, cooper2008asset, gomes2010levered, novymarx2013other, belo2022decomposing}.} The best comps should therefore be firms with similar financial positions, whatever their industry. Because the relevant notion of similarity is an unknown, non-linear function of many financial statement items, learning it is a natural task for modern machine learning \citep{gu2020empirical}.

The best-performing approach to identifying comps in our tests is \textsc{Forma-Comps}, a bespoke deep learning model we devise and train from scratch. \textsc{Forma-Comps} learns to map quarterly history for 78 financial statement items and an industry indicator into a $16\times1$ vector $z_{it}$ expressing the latent factors determining a given valuation multiple. These could include learned measures for growth rates, risk exposures, leverage, or anything else driving cross-firm differences in multiples. \textsc{Forma-Comps} is trained to find the mapping which results in firms with similar $z$ having similar multiples. Once trained, it values a target firm $i$ using average multiples among peer firms with $z_{jt}$ closest to $z_{it}$.

\textsc{Forma-Comps} analyzes financial statements using the ``\textsc{Forma}'' architecture from \cite{johnson2026long}, which treats statements as sets of $(\mathrm{account},\mathrm{quarter},\mathrm{value})$ tuples.\footnote{For example, if total assets were \$254m one quarter prior to the forecast date, the tuple set would contain $(\texttt{assets},-1,\$\mathrm{254m})$.} This representation has the advantage of processing incomplete statements without imputing missing values -- they are just omitted from the tuple set. Given this representation, \textsc{Forma} and \textsc{Forma-Comps} borrow the transformer architecture behind large language models (``LLMs''): map the tuples to initial embeddings; allow these embeddings to share context and interactions with each other using the attention mechanism of \cite{vaswani2017attention}; and predict unknown values using a final output head. Whereas \cite{johnson2026long} uses this architecture to forecast financial statements at long horizons, we use it to ``now-cast'' current market capitalization and generate the latent $z$. Crucially, unlike LLMs, \textsc{Forma-Comps} is not pre-trained with knowledge of companies or future markets. 

In out-of-sample tests, we find that a simple average multiple of the 20 nearest neighbors identified by \textsc{Forma-Comps} explains 69\% of cross-firm variation in log valuation ratios.\footnote{\textsc{Forma-Comps} explains 62.5\%, 69.5\%, 80.6\%, and 62.5\% of the variation in log P/B, P/E, P/S, and EV/EBITDA, respectively.} Heuristics matching on industry; size, growth, or profitability within the same industry; or text-based industry classifications \citep{hoberg2010product, hoberg2025scope}  only explain 15--33\%. Alternative training procedures and feature sets proposed in the academic literature also underperform: the \cite{bhojraj2002my} linear approach explains only 22.0\% and the \cite{geertsema2023relative} gradient-boosted machine (GBM) explains 56.5\% despite weighting all other firms rather than a few nearest neighbors. Non-linear machine learning architectures using the same features and 20 nearest neighbors produce strong performance (65--66\% $R^2$) but the gap below \textsc{Forma-Comps} remains statistically significant at the 1\% level.

Given the success of a purpose-trained transformer on this task, a natural question is how well off-the-shelf frontier LLMs perform it. Focusing on 2025 firm-months, we ask four frontier LLMs (Claude Opus 5.5 and Fable 5.2, and GPT-6 Astra and GPT-6.1 Sol) to list comparable firms given the same anonymized quarterly financial statement history and industry identifier we provide \textsc{Forma-Comps}. Their comps perform poorly ($R^2$ between 25\% and 29\%, versus 67\% for \textsc{Forma-Comps} on the same 2025 sample) and tilt heavily toward same-industry peers (62--66\% in the same GICS industry). Notably, because 2025 precedes these models' training cutoffs, look-ahead bias works strongly in the LLMs' favor. Confirming the severity of this contamination, a separate experiment shows the same LLMs correctly name 82--87\% of public firms from anonymized financial statements without web search. We therefore view 29\% as an upper bound on frontier LLMs' true out-of-sample ability to identify comps from financial statements.

Beyond its architecture, \textsc{Forma-Comps} differs from machine-learning models derived from \cite{bhojraj2002my} and \cite{geertsema2023relative} in choosing comps by similarity in a latent representation $z$ of a valuation ratio's determinants, rather than similarity in the fitted ratio itself. Two firms with very different expected growth and discount rates have distinct $z$ but may have similar predicted ratios; fitted-value approaches would pair them as comps, while \textsc{Forma-Comps} would not. Besides a higher OOS $R^2$, two patterns illustrate this deeper comparability. First, \textsc{Forma-Comps} peers are $1.39$--$2.30$ times closer in size, leverage, profitability, and sales growth than firms drawn at random, versus $1.03$--$1.38$ for non-linear fitted-value approaches. Second, its comps age better: its $R^2$ advantage over fitted-value approaches widens from 2.3--3.9pp at selection to 5.4--6.3pp one year later.

Our final tests examine what happens after a disagreement between \textsc{Forma-Comps} valuations and market prices. We find that firms valued above their market price subsequently earn higher stock returns over the next quarter ($t$-stat $2.91$) and year ($t$-stat $2.19$). The resulting return closes approximately 3\% of the initial valuation gap over a year, while changes in the comparables-based valuation close 35\%. Valuation gaps are persistent, with coefficients relating subsequent to initial gaps of $0.82$ after a quarter and $0.62$ after a year.

 \section{Contribution to literature}
 \label{sec:lit}
Our primary contribution is to the literature on selecting comps for relative valuation. The extant literature argues for combining industry and financial measures and shies away from recommending analysts abandon the same-industry norm. \cite{alford1992effect} finds that industry comps value firms as accurately as comps matched on size and profitability, and much subsequent work looks for better industry groupings using alternative classifications \citep{bhojraj2003s}, 10-K product descriptions \citep{hoberg2016text}, or the revealed perceptions of investors and analysts \citep{lee2015search,kaustia2021common}. Others select comps on accounting data using a similarity measure specified in advance: rank differences in a few financial ratios \citep{knudsen2017stick}, overlap in the line items firms report \citep{hoitash2023measure}, or the flows between a firm's accounts \citep{gun2025phoenix}. These find that industry is still valuable incrementally to financial similarity. Our deep learning approach outperforms these alternatives and leaves no incremental predictive power for industry.

Our analysis combines elements from \cite{bhojraj2002my} and \cite{geertsema2023relative} with several innovations. Like \cite{geertsema2023relative}, we use machine learning to map financials to multiples. A key difference, however, is that \cite{geertsema2023relative} bypass peer selection and predict log multiples directly using gradient-boosted trees, similar to earlier work estimating fair values by cross-sectional regressions \citep{rhodeskropf2005valuation,bartram2018agnostic,hanauer2022boosting}; their predictions can be rewritten as weighted averages across all firms in the training sample, but they do not use these weights to select a small set of comps. Like \cite{bhojraj2002my}, we retain the practitioner's estimator, an equal-weighted average across a short list of comps. Whereas \cite{bhojraj2002my} use fitted values from a linear regression to determine which firms belong on the list, \textsc{Forma-Comps} uses distance in a multidimensional representation.

More broadly, we contribute to the literature applying machine learning in asset pricing, which focuses primarily on predicting returns \citep{gu2020empirical,chen2024deep,kelly2025artificial} and fundamentals \citep{chen2022predicting,cao2024fundamental, johnson2026long} rather than valuation levels. Our approach is closest to work learning vector representations of firms from portfolio holdings \citep{gabaix2025asset} or text \citep{vamvourellis2023company,sarkar2025economic}. Our representations use financial statements alone, and so are available for the private firms and projects for which relative valuation is often used, and they are trained directly on the valuation task.

Finally, we contribute to the literature evaluating LLMs on financial tasks. A central concern is look-ahead bias, since LLMs' training data postdate most backtests \citep{glasserman2023assessing,sarkar2024lookahead,ludwig2025large}. Anonymizing the inputs is a common remedy, but \cite{lopezlira2025memorization} show that LLMs can still identify firms from anonymized text. We find the same for numbers: frontier LLMs name 82--87\% of firms from anonymized financial statements and an industry. Despite this advantage, the comps LLMs choose produce valuations less than half as accurate as those from \textsc{Forma-Comps}.

\section{Sample and task definition}
\label{sec:sample}
\subsection{Data}
\label{subsec:data}

The sample consists of common stocks (CRSP share codes 10--12) linked between CRSP and Compustat quarterly, excluding financial firms (SIC 6000--6999), from 2000 through 2025. The numerator of P/B, P/E, and P/S multiples is month-end market capitalization, summed across a company's common share classes. The numerator for EV/EBITDA is enterprise value, defined as market capitalization plus the book values of short-term debt, long-term debt, and preferred stock, less cash and short-term investments. The denominators are book equity from the latest quarter; or earnings, sales, or EBITDA summed over the latest four quarters, respectively. A firm-month enters a multiple's sample only if that denominator is positive, so loss-making firms drop out of the P/E sample but not the P/B sample. A fiscal quarter's financials become usable at the end of the month in which they were first filed, but never sooner than four months after the quarter ends, and expire twelve months after it ends.\footnote{We follow \cite{gu2020empirical} by requiring a minimum four-month lag after the quarter ends. This is conservative and mimics a setting in which we are valuing a private firm with slower reporting cycles.} Each firm-month takes its denominator, and any financial statement inputs, from its latest usable quarter. Appendix~\ref{app:data} gives the full definitions.

\subsection{Features and data processing}
\label{subsec:features}

\textsc{Forma-Comps} and the other machine learning models using complete financial statements use 12 quarters of 78 Compustat line items as input features, as in \cite{johnson2026long}. These 78 line items, listed in Appendix~\ref{app:items}, span the income statement, balance sheet, and cash flow statement. In our sample, 7.8\% of all features are missing, with some items missing in 40\% of firm-quarters and only 3.8\% of firm-quarters having every item available for all 12 lags. As detailed in Section~\ref{subsubsec:formacomps}, \textsc{Forma-Comps} natively allows for missing values without imputation. The other models using complete financial statements require imputing missing values, which we do using the cross-sectional approach of \cite{bryzgalova2022missing}. We also optionally include a Fama-French 48 industry indicator as a feature.

Raw line items differ across firms by orders of magnitude and have heavy tails, so we follow \cite{johnson2026long} in transforming them. We first divide every quarter's items by firm size\footnote{$\vert \mathrm{book\ liabilities} \vert + \vert \mathrm{book\ equity} \vert$ when both are available, total assets otherwise.} in the latest quarter, so that firms of different sizes are comparable, different quarters remain on the same scale, and no input reveals the firm's scale except size itself, which enters as a separate feature transformed like the other items. We then apply an inverse hyperbolic sine with an item-specific scale factor, which compresses large values as a logarithm does but is defined for zero and negative values, standardize each item using cross-sectional means and standard deviations from the trailing four quarters (using accounting data only, never market values), and cap the result at six standard deviations (Appendix~\ref{app:formacomps}).

\textsc{Forma-Comps} takes the transformed items directly, as a set of $(\mathrm{account},\mathrm{quarter},\mathrm{value})$ tuples. Ridge regression, the neural network, and gradient boosting (Section~\ref{subsubsec:fitted}) require a fixed-length vector of features, so for each item we provide its level in each of the latest four quarters and its year-over-year change, the difference between the transformed item and its value four quarters earlier, in each of the latest eight, 937 features in all including size. Levels and changes together span the same twelve quarters \textsc{Forma-Comps} sees. We use year-over-year changes rather than twelve quarterly levels because they remove seasonality and give the models approximate growth rates directly, without requiring them to learn differences of highly correlated levels.

\subsection{The relative valuation task}
\label{subsec:task}

We formalize the relative valuation task as taught in valuation courses and practiced by analysts: forecast a valuation using average multiples of public firms identified as comparable. Our objective is not to provide the optimal forecast of valuations or multiples, but rather to provide the best set of comparable firms to use within the relative valuation paradigm.

We value firm $i$ at month-end $t$ using four multiples: price-to-book (P/B); price-to-earnings (P/E); price-to-sales (P/S); and enterprise value to earnings before interest, taxes, depreciation, and amortization (EV/EBITDA). Let $y_{it}$ denote the log of one of these multiples. A comps method chooses a set $\mathcal{N}_K(i,t)$ of at most $K$ comparable firms other than $i$ and predicts $y_{it}$ using the mean\footnote{We find that using the median, trimmed mean, or inverse-distance-weighted mean either has no significant impact on performance or worsens performance.} of $y_{jt}$ among the comps:
\begin{equation}
\hat{y}_{it} = \frac{1}{|\mathcal{N}_K(i,t)|}\sum_{j\in\mathcal{N}_K(i,t)} y_{jt}.
\label{eq:knn}
\end{equation}
Our primary analyses consider $K\le 20$, a list short enough for an analyst to review. Each method differs only in which firms it chooses to populate the set $\mathcal{N}_K(i,t)$.\footnote{The exceptions are two baselines that take the median or the mean of every other firm in the firm's industry that month, and the \cite{geertsema2023relative} gradient-boosted model, which values firms directly ($\dagger$ in the tables).} For each method and multiple, we choose among 20 specifications: $K\in\{2,5,10,20\}$, crossed with no industry restriction or a requirement that comps share firm $i$'s industry at one of GICS levels 1--4 (2-, 4-, 6- and 8-digit codes). Baselines that match on a characteristic within the industry choose only among GICS3 peers.

\subsection{Out-of-sample design}
\label{subsec:oos}

We evaluate models on a sample designed to be out-of-sample both cross-sectionally and in the time-series. To ensure that firms in the test sample were never seen in training, we assign firms to five folds by a fixed hash of their identifiers, estimate every model on four folds, and score only firms in the fifth. Firms in the held-out fold remain eligible as comps for other firms, since an analyst can observe every public firm's price. To ensure that time-series information is strictly point-in-time, all four complete-financials machine learning models (e.g., \textsc{Forma-Comps}) are estimated without pretrained weights and retrained each December on the previous 40 quarters of training-fold firms only (using historical point-in-time GICS codes and a minimum four-month filing lag), then held fixed to value held-out firms over the following twelve months. The only exceptions to this lagged schedule are two benchmarks included for comparison: the \cite{geertsema2023relative} replication, which follows their design by fitting each month's training-fold cross-section contemporaneously, and the frontier LLMs, whose training cutoffs postdate our 2025 test year and therefore provide a look-ahead-advantaged benchmark rather than an out-of-sample test.

\subsection{Evaluation}
\label{subsec:panel}

We score every method on the same 192 monthly cross-sections from January 2010 through December 2025. The panel begins with the period \cite{johnson2026long} hold out when training \textsc{Forma}, so the \textsc{Forma} hyperparameters that \textsc{Forma-Comps} adopts were tuned on earlier years. For each multiple, the panel contains every firm-month with a valid multiple, whether or not a method has the inputs to value it, so adding a method never changes the sample. Where a method does not value a firm-month, we substitute the median log multiple of the firm's other peers in its GICS3 industry that month, our first baseline.\footnote{Appendix~\ref{app:fallback} gives the fallback for firms with no GICS code or a thin industry.} The held-out fold contains 124,657 firm-months, from 1,392 firms, with at least one valid multiple (Table~\ref{tab:accuracy}, Panel C).

Our main accuracy measure is the time-series average across 192 months of the cross-sectional $R^2$ for the log multiple:
\begin{equation}
R^2_t = 1-\frac{\sum_i (y_{it}-\hat{y}_{it})^2}{\sum_i (y_{it}-\bar{y}_t)^2},
\label{eq:r2}
\end{equation}
computed over the month's held-out firms, with $\bar{y}_t$ their cross-sectional mean. Scaling by the month's cross-sectional variance makes $R^2_t$ a measure of how much cross-firm variation a method explains. Predictions are not demeaned, so a method that misses the month's level is penalized. We test differences between methods using Newey-West standard errors with six lags applied to the monthly differences in $R^2_t$, treating each month as a single observation.

We also report the median absolute valuation error $|\exp(\hat{y}_{it}-y_{it})-1|$, the percentage error in implied market equity (enterprise value for EV/EBITDA), and coverage, the share of firm-months a method values itself. Appendix~\ref{app:panel} details the panel, folds, and fallback, and Appendix~\ref{app:metrics} the metrics.

\section{Empirical models for financial similarity}
\label{sec:models}
We evaluate five categories of empirical models: industry heuristics; text-based peers; two approaches from the academic literature; choices of frontier LLMs; and machine learning on the complete financial statements. Appendix~\ref{app:technical} provides additional details. Unless otherwise stated, each model predicts valuations using a mean across the $K$ comps it selects.

\subsection{Industry and text-based baselines}
\label{subsec:baselines}

Our first set of comps-identification procedures mimics the heuristics used in practice to identify same-industry comps. This category requires no estimation.

\textbf{Industry median} forecasts multiples using the median of every other member of firm $i$'s GICS3 industry. We use GICS3 as our industry classification because \cite{bhojraj2003s} show it predicts valuation multiples better than alternative classifications. \textbf{Industry mean} uses the mean of every other member of firm $i$'s GICS3 industry.

Three further heuristics select as comps the $K$ firms within the same GICS3 industry that are closest to firm $i$ on a single observable metric. \textbf{Industry + size} selects on log total assets. \textbf{Industry + profitability} selects on trailing four-quarter return on equity when forecasting P/B and P/E, and on trailing four-quarter EBITDA margin when forecasting P/S and EV/EBITDA. \textbf{Industry + sales growth} selects on the log change in trailing four-quarter sales from a year earlier.

Text-based peers are the $K$ firms whose 10-K business descriptions are most similar to firm $i$'s, measured by the product words they share (\textbf{TNIC}; \citealp{hoberg2016text}) or by a vector representation of the full text (\textbf{ETNIC}; \citealp{hoberg2025scope}).\footnote{Months in year $Y$ use the similarity scores for fiscal year $Y-1$, the latest available at the time. The scores end in 2023, so months in 2025 also use 2023.}

\subsection{Approaches from the literature}
\label{subsec:literature}

We replicate two approaches from the literature, applying both their procedure and their feature set to our sample. \textbf{Warranted multiple (Bhojraj--Lee)} replicates \cite{bhojraj2002my} by linearly regressing multiples on the harmonic mean multiples of the firm's industry and a few characteristics: operating margin, analysts' long-term growth forecast, leverage, return on equity or on net operating assets, and R\&D intensity. The fitted value is the firm's ``warranted multiple,'' and its comps are the $K$ firms with the closest warranted multiples. We follow the variable definitions and sample filters in \cite{bhojraj2002my} and re-estimate the regressions each June.\footnote{We use their P/B regression for P/B, their enterprise-value-to-sales regression for P/S and EV/EBITDA, and the analogous P/E regression of \cite{bhojraj2003international} for P/E.} Firms without an analyst growth forecast are outside their sample but in ours. We impute one from financial statements to compute these firms' warranted multiples, but not to estimate the regressions (Appendix~\ref{app:bl}).

\textbf{Gradient boosting (Geertsema--Lu)} replicates \cite{geertsema2023relative}, who each month fit gradient-boosted regression trees that predict the log multiple from 97 firm characteristics (financial ratios, accounting-based return predictors, size, market beta, and industry) and use the fitted value as the valuation. We use their inputs and model settings, fitting each month's model to the training-fold firms in that month's cross-section. It is therefore the only method estimated on the current month's multiples; the others are estimated on past data. It is also the only method that values a firm directly rather than by averaging the multiples of firms it selects as comps.

\subsection{Large language models}
\label{subsec:llms}

Our next comparison asks frontier LLMs to choose comps, deliberately as a look-ahead-advantaged upper bound rather than an out-of-sample test, since our 2025 evaluation year precedes these models' knowledge cutoffs. We use four models: Claude Opus 5.5 and Fable 5.2 from Anthropic, and GPT-6 Astra and GPT-6.1 Sol from OpenAI, each at medium reasoning effort. The prompt gives firm $i$'s latest twelve quarters of financial statements in millions of dollars,\footnote{The statements show 73 of our 78 line items, omitting five aggregates constructed from other items, such as working capital and free cash flow. Appendix~\ref{app:llm} gives the prompt's instruction.} its Fama-French 48 industry, and the valuation date, but no name, ticker, or other identifier. It describes the firm as a private company and asks for the 40 U.S.-listed public companies to use as comps when valuing it with our four multiples on that date, ranked from most to least comparable. The LLMs have no access to web search or other tools, so their lists draw only on the prompt and their training.

We match each of the 40 provided companies to our sample by ticker and name, with hand-checked corrections for renamed and delisted companies. We then drop companies we cannot match, firm $i$ itself, repeats, and companies without a valid multiple that month. We value firm $i$ using Equation~\eqref{eq:knn} with the first $K$ remaining companies on the list. We request a new list in months where a new quarter of firm $i$'s financial statements becomes usable, and use it until the next one does. We run this comparison only for 2025, on the 8,424 firm-months of the 751 held-out firms with at least four quarters of financial statements.

Unlike our other tests, this one is not out-of-sample because 2025 precedes these models' knowledge cutoffs. An LLM that recognizes firm $i$ from its financial statements may know its market multiples and the peers analysts use for it, neither of which are available to other models we test or would be available for a private firm. We measure how often this happens by sending each LLM a second request for each firm, with the same financial statements, asking for its three best guesses of the company's name and ticker. We count the firm as identified when the guess the LLM considers most likely is correct.

\subsection{Machine learning on complete financials}
\label{subsec:ml}

The remaining four methods use the complete financial statements as predictive features, as described in Section~\ref{subsec:features}. None takes the firm's price or other market data as an input, so each could value a private firm. All four are re-estimated each December (Section~\ref{subsec:oos}) and choose as comps the $K$ firms closest to firm $i$ on a measure the model produces.

\subsubsection{Fitted-value approaches}
\label{subsubsec:fitted}

The first three full-statement models apply the \cite{bhojraj2002my} design to complete financial statements: predict the multiple, then choose as comps the firms with the closest fitted values. \textbf{Ridge regression} is an $L_2$-penalized regression fit separately to each log multiple. \textbf{Neural network} (three hidden layers) and \textbf{Gradient boosting} (regression trees) are the standard non-linear alternatives in asset pricing \citep{gu2020empirical}. Both are trained to predict a single target, the log of market capitalization divided by firm size. Adding back log size and subtracting the log of a multiple's denominator gives the implied log multiple, so one model supplies the fitted values for all four multiples.\footnote{For EV/EBITDA, we add net debt to the fitted market capitalization before taking logs.} Our gradient boosting differs from that of \cite{geertsema2023relative} in its inputs, target, estimation on past data, and use of fitted values to choose comps rather than to predict multiples directly.

\subsubsection{\textsc{Forma-Comps}}
\label{subsubsec:formacomps}

\textsc{Forma-Comps} reads financial statements as \textsc{Forma} does \citep{johnson2026long}: as the set of $(\mathrm{account},\allowbreak\mathrm{quarter},\allowbreak\mathrm{value})$ tuples the firm reported over the latest twelve quarters, with its Fama-French 48 industry as one more element. Importantly, while we adopt \textsc{Forma}'s architecture and optimizer settings unchanged (which \citealp{johnson2026long} tuned prior to 2010), we reuse none of its trained weights: \textsc{Forma-Comps} is initialized randomly for the first rolling window (December 2009) and updated each subsequent December from the previous December's checkpoint using only the prior 40 quarters of training-fold firms. The information is the same as the fitted-value approaches receive, but unreported items and quarters are simply absent from the set, so nothing is imputed. Any subset of the tuples can be ``masked,'' meaning the model does not see their values and is asked to predict them instead. A transformer \citep{vaswani2017attention} then represents each tuple as a vector of numbers, its ``embedding,'' and updates every embedding using all the others, so the contribution of each tuple depends on the rest of the statements. A final output layer turns each masked tuple's embedding into a mean and variance forecast of its value.

\textsc{Forma-Comps} extends the \textsc{Forma} architecture in two ways, illustrated in Figure~\ref{fig:architecture}. First, we add an always-masked tuple for current ($q=0$) market capitalization, which teaches the model to estimate current valuations from financial statements. Second, we add a ``comps layer'' for each multiple. Its inputs are the final embedding of the market capitalization tuple and the fitted multiple implied by the model's market capitalization forecast, computed as in Section~\ref{subsubsec:fitted}, and its output is a vector $z_{it}\in\mathbb{R}^{16}$. Including both the embedding and the fitted multiple allows \textsc{Forma-Comps} to combine similarity in fitted values with similarity in a latent representation of the financial statements.

\begin{figure}[t]
    \caption{\textsc{Forma-Comps} Architecture}
    \label{fig:architecture}
This figure illustrates how \textsc{Forma-Comps} maps firm $i$'s financial statements at date $t$ into the vector $z_{it}$ used to choose comps. Solid arrows show the flow from inputs to outputs. The fitted multiple is the multiple implied by the output layer's forecast of market capitalization. There is one comps layer, and so one $z_{it}$, for each of the four multiples. Dashed boxes and arrows show the two components of the training loss in Equation~\eqref{eq:loss}.
\vspace{6pt}

\begin{center}
\begin{tikzpicture}[
    font=\footnotesize,
    box/.style={draw, rounded corners=2pt, align=center, inner sep=4pt, minimum height=1.05cm},
    loss/.style={draw, dashed, rounded corners=2pt, align=center, inner sep=3pt, minimum height=0.8cm},
    flow/.style={-{Latex[length=2mm]}, semithick},
    lossflow/.style={-{Latex[length=2mm]}, semithick, dashed},
]
\node[box, text width=3.8cm] (inputs) {\textbf{Inputs}\\[2pt] $(\mathrm{account},\mathrm{quarter},\mathrm{value})$\\ tuples, 12 quarters\\[2pt] Industry\\[2pt] Market cap.\ (masked)};
\node[box, text width=2.3cm, right=0.65cm of inputs] (tf) {\textbf{Transformer}\\[2pt] one embedding per tuple};
\node[box, text width=2.7cm, right=2.3cm of tf, yshift=1.35cm] (out) {\textbf{Output layer}\\[2pt] mean and variance of masked values};
\node[box, text width=2.7cm, right=2.3cm of tf, yshift=-1.35cm] (head) {\textbf{Comps layer}\\[2pt] one per multiple};
\node[box, text width=1.5cm, right=0.75cm of head] (z) {$z_{it}\in\mathbb{R}^{16}$};
\node[loss, text width=1.5cm, right=0.75cm of out] (lmask) {$\mathcal{L}^{\mathrm{mask}}$};
\node[loss, text width=1.5cm, above=0.45cm of z] (lpair) {$\mathcal{L}^{\mathrm{pair}}$};
\draw[flow] (inputs) -- (tf);
\draw[flow] (tf.east) -- ++(0.3,0) |- node[pos=0.75, above, font=\scriptsize, align=center] {masked\\embeddings} (out.west);
\draw[flow] (tf.east) -- ++(0.3,0) |- node[pos=0.75, below, font=\scriptsize, align=center] {market cap.\\embedding} (head.west);
\draw[flow] (out.south) -- node[right, font=\scriptsize] {fitted multiple} (head.north);
\draw[flow] (head) -- (z);
\draw[lossflow] (out) -- (lmask);
\draw[lossflow] (z) -- (lpair);
\end{tikzpicture}
\end{center}
\end{figure}

In training, we mask market capitalization and a random subset of the statement tuples and minimize a combination of two loss functions:
\begin{align}
\mathcal{L} &= \mathcal{L}^{\mathrm{mask}} + \gamma \sum_{\mathrm{multiples}} \mathcal{L}^{\mathrm{pair}}, \label{eq:loss}\\
\mathcal{L}^{\mathrm{mask}} &= -\frac{1}{|\mathcal{M}|}\sum_{m\in\mathcal{M}} \log \phi\left(x_m;\,\hat{\mu}_m,\hat{\sigma}^2_m\right), \label{eq:maskloss}\\
\mathcal{L}^{\mathrm{pair}} &= \frac{1}{|\mathcal{P}|}\sum_{(i,j)\in\mathcal{P}} \Big(\lVert z_{it}-z_{jt}\rVert^{2}-\left(y_{it}-y_{jt}\right)^{2}\Big)^{2}. \label{eq:pairloss}
\end{align}
$\mathcal{L}^{\mathrm{mask}}$ is \textsc{Forma}'s loss: $\mathcal{M}$ is the set of masked tuples, including market capitalization, $x_m$ the true (transformed) value of tuple $m$, and $\phi$ the normal density with the model's predicted mean $\hat{\mu}_m$ and variance $\hat{\sigma}^2_m$.\footnote{As in \textsc{Forma}, each term is also weighted by the predicted standard deviation. Appendix~\ref{app:formacomps} gives the exact form of each loss.} $\mathcal{L}^{\mathrm{pair}}$ is new for \textsc{Forma-Comps}. It is computed separately for each multiple, with $z_{it}$ that multiple's comps-layer output, $y_{it}$ its log multiple, and $\mathcal{P}$ the set of pairs of training-fold firms in the same month. This loss is small when squared distance in $z$ matches the squared difference in log multiples.\footnote{In training, log multiples are winsorized and standardized within quarter.} We set the weight $\gamma$ so that the two components are of equal size when training begins.

After training, \textsc{Forma-Comps} chooses comps for firm $i$ as the $K$ firms with the smallest $\lVert z_{it}-z_{jt}\rVert$, with $z$ computed without masking any tuple other than market capitalization.

\textsc{Forma-Comps}' training differs from that of the fitted-value models because it targets similarity in multiples between pairs of firms, rather than predicting the multiple and obtaining comps as a by-product. To understand the potential advantages of this approach, consider the expected squared difference in a pair of firms' multiples given their financial statements, the quantity $\mathcal{L}^{\mathrm{pair}}$ trains $\lVert z_{it}-z_{jt}\rVert^{2}$ to match and the quantity we want to be small for a firm's comps:
\begin{equation}
E\left[(y_{it}-y_{jt})^{2}\right] = \left(E[y_{it}]-E[y_{jt}]\right)^{2} + \mathrm{Var}\left(\varepsilon_{it}-\varepsilon_{jt}\right),
\label{eq:decomp}
\end{equation}
where expectations are conditional on both firms' statements and $\varepsilon_{it}=y_{it}-E[y_{it}]$ is the part of firm $i$'s multiple the statements do not predict. Fitted-value approaches choose comps on an estimate of the first term alone, which is the right choice only if the second term is the same for every candidate. The second term is small when the unpredicted parts of the two firms' multiples are small or strongly positively correlated. For example, if a model can learn which firms' multiples co-move when market conditions change, it can choose comps for which this second term is smaller. A single fitted value is less likely to identify such firms because it gives the same value to a firm with high expected growth and a high discount rate as to one with low growth and a low discount rate, even though their multiples respond differently when discount rates change. The 16 dimensions of $z$ have the potential to separate them, and thereby identify pairs with smaller $\mathrm{Var}\left(\varepsilon_{it}-\varepsilon_{jt}\right)$.

\subsection{Seed ensembles}
\label{subsec:ensembles}

Because neural network estimates depend on random starting values, we train \textsc{Forma-Comps} and the neural network five times each and choose comps on the average of the five sets of squared distances, each first divided by its mean across the month's pairs of firms so that every run counts equally. Averaging distances rather than valuations keeps each valuation an equal-weighted average of $K$ comps (Appendix~\ref{app:ensemble}). Ridge regression and gradient boosting have no random start and are estimated once.

\section{Results}
\label{sec:results}
\subsection{Valuation accuracy}
\label{subsec:accuracy}

\begin{figure}[ht!]
    \caption{Valuation Accuracy by Method}
    \label{fig:headline}
This figure presents the out-of-sample accuracy of each relative valuation method. Accuracy is the within-date $R^2$ of the log valuation multiple, in percent: the time-series average of monthly cross-sectional $R^2$s, averaged across P/B, P/E, P/S, and EV/EBITDA. Methods are ranked by accuracy and shaded by family: practitioner and literature comparables, which use industry membership, a small number of characteristics, or text-based similarity, and methods that use the complete financial statements. $^{\dagger}$ denotes a method that values the firm directly rather than averaging its comparables' multiples. All machine learning methods using complete financial statements are estimated without pretrained weights and retrained each December on the prior ten years of training-fold firms only. The sample is 192 monthly cross-sections from January 2010 through December 2025, excluding financial firms (SIC 6000--6999), restricted to firms held out of every model's training sample.
\vspace{12pt}
~

\begin{center}
\includegraphics[width=\linewidth]{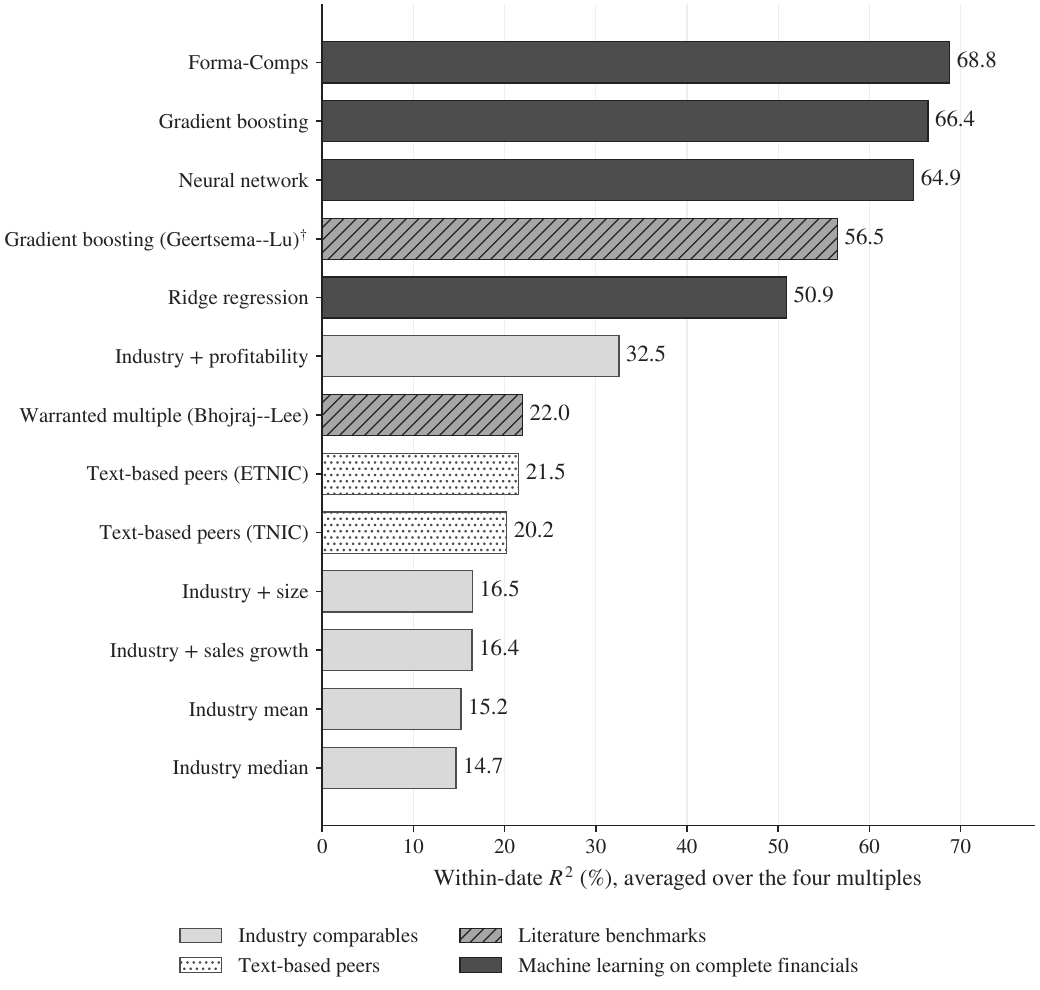}
\end{center}
\end{figure}

Table~\ref{tab:accuracy} and Figure~\ref{fig:headline} present our main result: comps chosen on financial similarity value firms far more accurately than comps chosen within industry. Averaged across the four multiples, the industry median explains 14.7\% of cross-firm variation in log multiples, and choosing the industry peers closest in size or sales growth raises this by less than 2pp. Text-based peers explain 20.2--21.5\% and the \cite{bhojraj2002my} warranted multiple 22.0\%. The most accurate of these heuristics is Industry + profitability, which explains 32.5\%, more than twice the industry median.

Methods that choose comps using the complete financial statements explain 50.9--68.8\%. Ridge regression, which applies the \cite{bhojraj2002my} design to the complete financial statements, is the least accurate. Its non-linear counterparts, the neural network and gradient boosting, explain 64.9\% and 66.4\%. \textsc{Forma-Comps} is the most accurate method for every multiple, with an average $R^2$ of 68.8\%, 2.4pp above gradient boosting. Its advantage over every other method is significant at the 1\% level for every multiple. In Panel B, the median absolute valuation error is 29\% for \textsc{Forma-Comps}, compared to 31\% for gradient boosting, 42\% for Industry + profitability, and 47\% for the industry median.

The \cite{geertsema2023relative} replication GBM explains 56.5\%, despite being estimated on the current month's training-fold multiples and valuing firms directly rather than averaging a few nearest neighbors. Averaging the multiples of the 20 comps chosen by the neural network, gradient boosting, or \textsc{Forma-Comps}, all estimated on past data, is more accurate. Valuing a firm using a short list of comps, as practitioners do, therefore need not reduce accuracy.

\begin{figure}[ht!]
    \caption{Valuation Accuracy over Time}
    \label{fig:r2_over_time}
This figure presents the within-date $R^2$ of the log valuation multiple, in percent, by calendar year for \textsc{Forma-Comps}, gradient boosting, the neural network, ridge regression, and industry peers matched on profitability. Each point is the average of the year's monthly cross-sectional $R^2$s. Panels A through D show P/B, P/E, P/S, and EV/EBITDA, respectively. The four panels share one vertical scale, which starts at zero, so a year with a negative $R^2$ falls below the panel. The four machine learning lines reflect models estimated without pretrained weights and retrained each December on strictly prior data from separate firms; open diamonds mark the 2025 $R^2$s of the four large language models in Figure~\ref{fig:llm} (which are in-sample, as 2025 precedes their training cutoffs), on that figure's slightly smaller sample (requiring at least four quarters of statements and a valid list from every LLM), where the other methods' 2025 $R^2$s are within 0.3 percentage points of those shown. The sample is 192 monthly cross-sections from January 2010 through December 2025, excluding financial firms (SIC 6000--6999), restricted to firms held out of every model's training sample.
\vspace{12pt}
~

\begin{center}
\includegraphics[width=\linewidth]{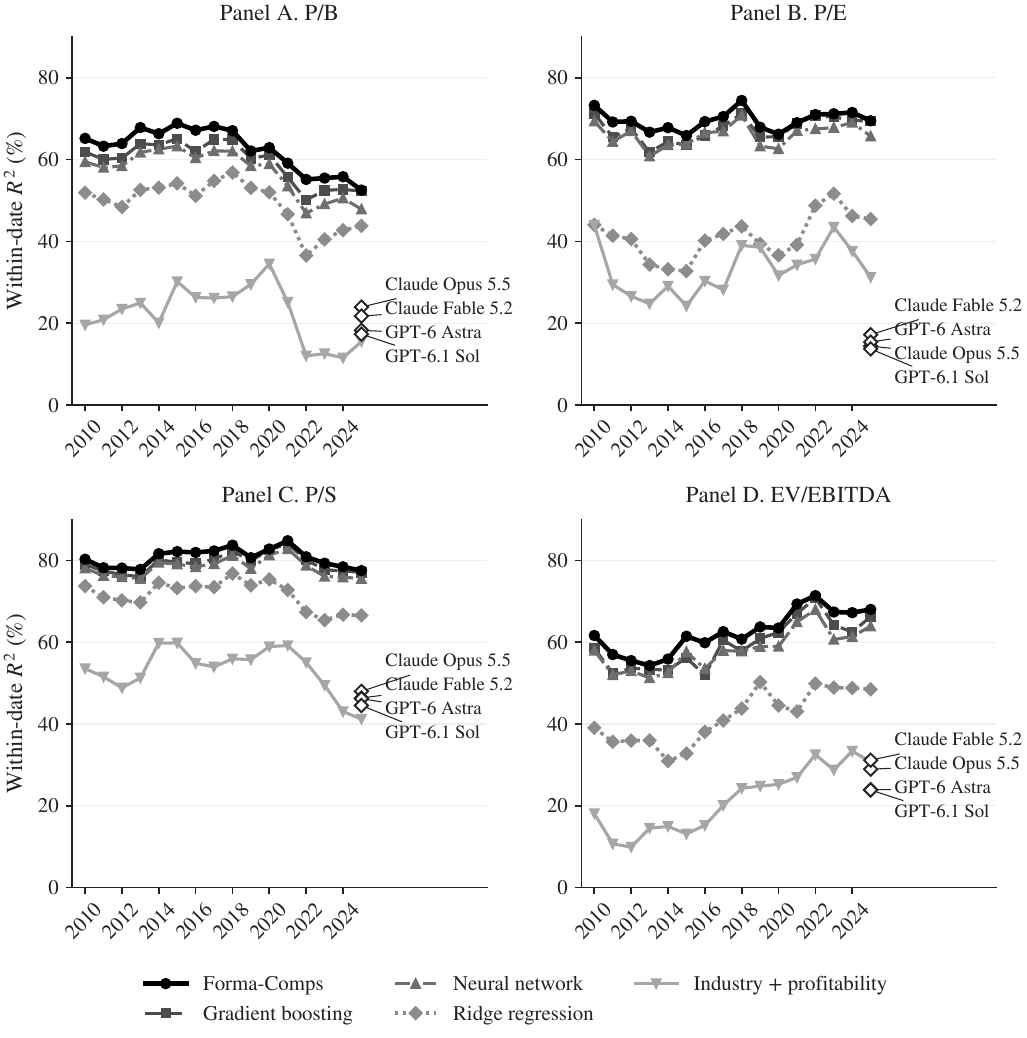}
\end{center}
\end{figure}

Figure~\ref{fig:r2_over_time} shows that \textsc{Forma-Comps} is the most accurate of the plotted methods in each of the 16 years for every multiple. Its $R^2$ averaged across multiples is between 66.6\% and 71.5\% every year.\footnote{Performance is less stable by multiple. P/B has become harder to explain for every method since 2022.} It is also the most accurate of the methods in Table~\ref{tab:buckets} within every subsample formed on firm tenure, size, or the number of line items reported. Firms with fewer than four quarters of Compustat history, 1\% of the sample, are the hardest to value. \textsc{Forma-Comps} explains 43.4\% of the variation in their multiples and gradient boosting 41.0\%, whereas industry and text-based methods explain almost none ($-7.9$\% to 0.7\%, where a negative $R^2$ is less accurate than the month's average multiple). Short financial histories are also typical of the private firms and projects for which relative valuation is often used.

\subsection{Industry versus financial comps}
\label{subsec:industry}

\begin{figure}[ht!]
    \caption{Industry versus Financial Comparables}
    \label{fig:industry}
This figure presents the accuracy and industry composition of comparables for the methods that use the complete financial statements. Panel A shows the within-date $R^2$ of the log valuation multiple, in percent and averaged across the four multiples, using each method's $K=20$ unrestricted comparables (filled bars) and for a version retrained without any industry input (hatched bars). Panel B shows the fraction of those comparables in the target firm's GICS industry (level 3); the dotted line marks the fraction for a random firm from the same month. Panel C shows the within-date $R^2$ when comparables must share the target firm's GICS sector, industry group, industry, or sub-industry (levels 1 to 4). $^{\dagger}$ The retrained \textsc{Forma-Comps} also has a different random initialization. The underlying values are reported in Table \ref{tab:industry}. The sample is 192 monthly cross-sections from January 2010 through December 2025, excluding financial firms (SIC 6000--6999), restricted to firms held out of every model's training sample.
\vspace{12pt}
~

\begin{center}
\includegraphics[width=\linewidth]{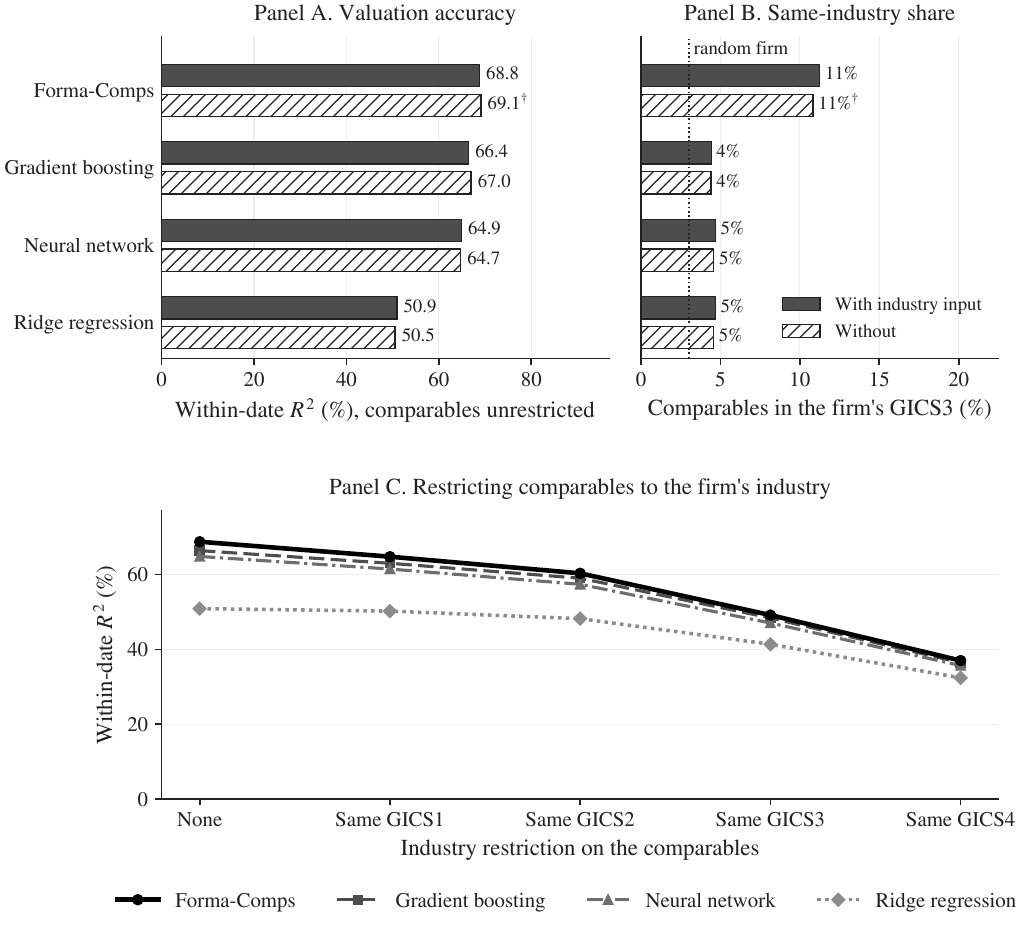}
\end{center}
\end{figure}

Table~\ref{tab:industry} and Figure~\ref{fig:industry} examine the role of industry for the methods that use the complete financial statements. The table and figure fix $K=20$ rather than choosing $K$ for each multiple, so some values differ from Table~\ref{tab:accuracy}.

We find that these methods rarely choose same-industry comps. Only 11\% of \textsc{Forma-Comps} peers share the target's GICS3 industry, and only 4--5\% of those chosen by the non-linear fitted-value approaches, compared to 3\% for a firm drawn at random and 47--48\% for text-based peers.

Requiring comps to share the target's industry lowers accuracy, and the narrower the industry definition, the larger the loss. \textsc{Forma-Comps}' $R^2$ falls from 68.8\% with no restriction to 64.8\% within GICS1, 60.4\% within GICS2, 49.2\% within GICS3, and 37.0\% within GICS4. The 19.6pp loss from the GICS3 restriction is similar to the 17.8--18.0pp lost by the neural network and gradient boosting. The comps these methods find outside the target's industry are therefore better than the closest financial matches within it. Financial similarity is still useful within industry: among GICS3 peers, \textsc{Forma-Comps} explains 49.2\%, compared to 15.2--28.1\% for the industry heuristics in Table~\ref{tab:industry}.

Removing industry as an input has almost no effect. Retraining each model without its Fama-French industry indicator changes its $R^2$ by at most 0.6pp in either direction, and the $R^2$ of \textsc{Forma-Comps} rises by 0.3pp.\footnote{The retrained \textsc{Forma-Comps} also uses different random starting values. This is unavoidable as the parameter count is lower without the learned industry encodings.} The share of same-industry comps is unchanged, at 11\% for \textsc{Forma-Comps}. \textsc{Forma-Comps} therefore chooses same-industry comps more than three times as often as chance because firms in the same industry have similar financial statements, and not because it is given the industry.

These results suggest that industry membership contains little information about multiples that is not already in the financial statements. By contrast, the \cite{bhojraj2002my} warranted multiple, whose fitted value uses only a few characteristics, gains 3.4pp when its comps are restricted to the target's GICS3 industry. Industry therefore helps when financial similarity is measured with a few characteristics, which may explain why prior studies find it incrementally valuable, but not when it is measured using complete financial statements and modern machine learning techniques.

\subsection{Comps chosen by large language models}
\label{subsec:llm_results}

We next ask whether frontier LLMs choose effective comps when given the same anonymized financial statement and industry information, as detailed in Section~\ref{subsec:llms}. Panel A of Figure~\ref{fig:llm} shows that comps chosen by LLMs explain only 24.9--29.1\% of the variation in log multiples, compared to 66.9\% for \textsc{Forma-Comps} and 29.7\% for Industry + profitability on the same 2025-only sample of firm-months. This failure is consistent with broader failures of LLMs at quantitative forecasting tasks \citep{tan2024language, johnson2026long}, and suggests caution about their use for identifying comps in practice. 

Crucially, any look-ahead bias works in the LLMs' favor because 2025 precedes every model's knowledge cutoff. Panel C confirms that anonymization does not prevent memorization: each LLM correctly names 82--87\% of target firms from the same anonymized statements without web search, enabling it to draw on pretraining knowledge of the firm, its valuation, and its analyst peers. We therefore view 29\% as an upper bound on frontier LLMs' true OOS ability to select comps from financial statements.

Why do frontier LLMs perform so poorly even when they recognize over four-fifths of the firms? Panel B points directly to the same-industry convention: 62--66\% of LLM-chosen comps share the target's GICS3 industry, compared to 11\% for \textsc{Forma-Comps}. Rather than learning financial similarity from the statements, LLMs appear to inherit the accuracy-limiting textbook and sell-side practice of naming industry peers. 

\subsection{Financial similarity and persistence of comps}
\label{subsec:deeper}

We next analyze whether complete financial statement models produce comps with truly similar fundamental determinants or with coincidentally similar valuation ratios. As discussed in Section~\ref{subsubsec:formacomps}, we expect \textsc{Forma-Comps} to perform better on these metrics to the extent it uses information in the financial statements, in addition to the forecasted multiples, to form the latent $z$ vector.

\begin{figure}[ht!]
    \caption{Financial Similarity of Comparable Firms}
    \label{fig:similarity}
This figure presents the similarity of each method's comparables to the target firm on five financial characteristics: size (log total assets), leverage (total liabilities divided by total assets), trailing return on equity, trailing EBITDA margin, and trailing sales growth. For each characteristic, we compute the median absolute difference between a target firm and 20 firms drawn at random from the same month, divided by the median absolute difference between the target firm and its $K=20$ unrestricted comparables, and average this ratio across the four multiples. The dotted line marks a ratio of one. The methods that use the complete financial statements choose comparables by distance in the space each one learns. The sample is 192 monthly cross-sections from January 2010 through December 2025, excluding financial firms (SIC 6000--6999), restricted to firms held out of every model's training sample and, for each method, to the firm-months it values itself.
\vspace{12pt}
~

\begin{center}
\includegraphics[width=\linewidth]{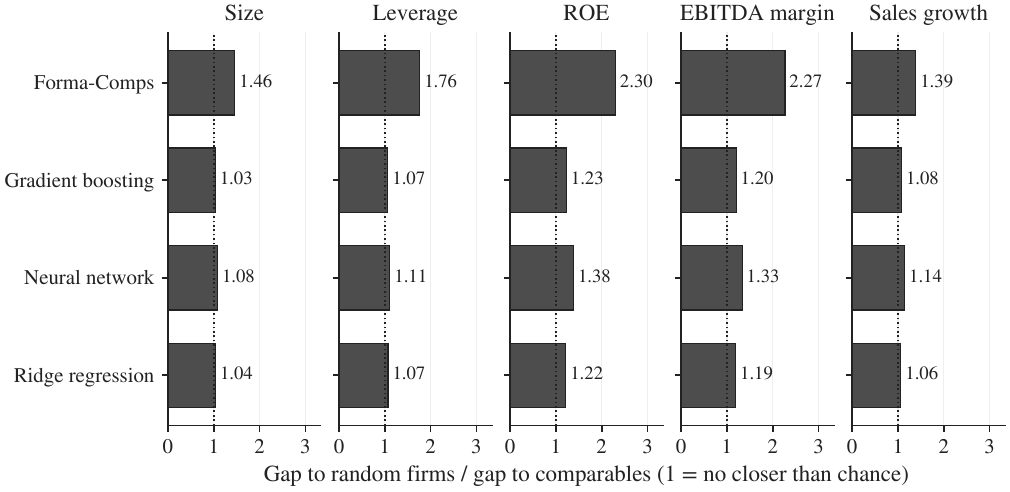}
\end{center}
\end{figure}

Figure~\ref{fig:similarity} examines whether peer firms are more similar than random firms along five characteristics an analyst would consider. A ratio of one means comps are no closer to the target than a firm drawn at random. \textsc{Forma-Comps} peers are 1.39--1.46 times closer in sales growth and size, 1.76 times closer in leverage, and 2.27--2.30 times closer in EBITDA margin and return on equity. The corresponding ratios for the non-linear fitted-value approaches are 1.20--1.38 for the two profitability measures and no more than 1.14 for size, leverage, and sales growth. Apart from profitability, their comps are almost as different from the target as a random firm.

\begin{figure}[ht!]
    \caption{Persistence of Comparables' Effectiveness}
    \label{fig:decay}
This figure presents the accuracy at later dates of comparables chosen at date $t$. For each target firm, we select its $K=20$ unrestricted comparables at month $t$ and hold the set fixed, dropping comparables that leave the sample. Panel A shows the within-date $R^2$ of the log valuation multiple, in percent and averaged across the four multiples, at month $t+h$. Panel B shows the rank correlation between pairwise distances in each method's similarity space at $t$ and at $t+h$, computed for a fixed sample of firm pairs and averaged across months. The sample is 192 monthly cross-sections from January 2010 through December 2025, excluding financial firms (SIC 6000--6999), restricted to firms held out of every model's training sample and, for each method, to the firm-months it values.
\vspace{12pt}
~

\begin{center}
\includegraphics[width=\linewidth]{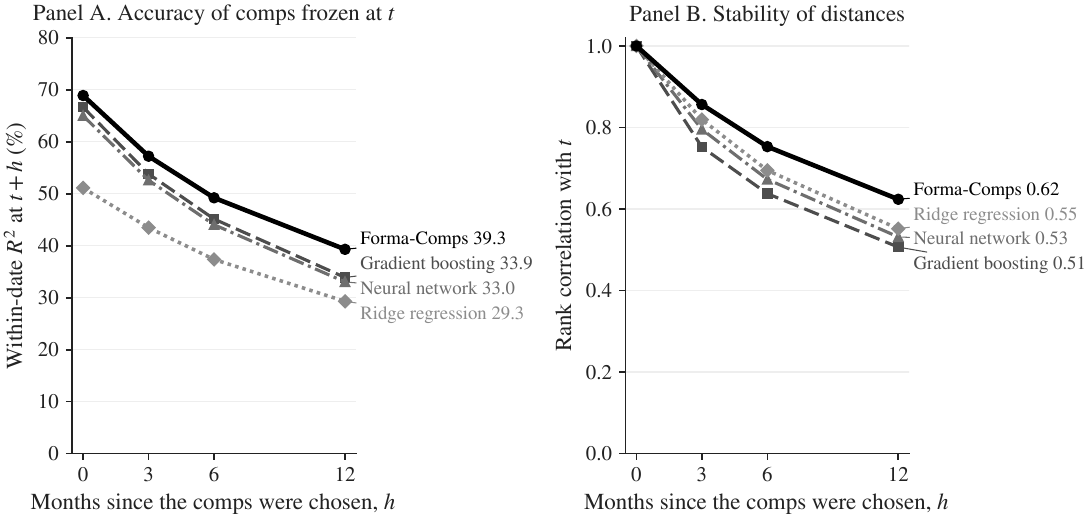}
\end{center}
\end{figure}

If comps share the target's underlying determinants, their multiples should keep tracking the target's as fundamentals and market conditions change. Figure~\ref{fig:decay} holds each target's 20 comps fixed from month $t$ and values it at later dates using their updated multiples. The $R^2$ of every method declines as its comps age, but \textsc{Forma-Comps}' advantage over the non-linear fitted-value approaches widens: from 2.3pp when comps are chosen to 5.4pp a year later over gradient boosting, and from 3.9pp to 6.3pp over the neural network. After a year, \textsc{Forma-Comps} peers still explain 39.3\%, more than any industry or text-based method explains with newly chosen comps. Distances between pairs of firms are also more persistent for \textsc{Forma-Comps}, with a rank correlation between a pair's distances a year apart of 0.62, compared to 0.51--0.53 for the non-linear fitted-value approaches (Panel B).

\subsection{Implementation choices}
\label{subsec:choices}

\begin{figure}[ht!]
    \caption{Valuation Accuracy and the Number of Comparables}
    \label{fig:k}
This figure presents the within-date $R^2$ of the log valuation multiple, in percent and averaged across the four multiples, as a function of the number of comparables $K$, using equal weights and no industry restriction. The underlying values are reported in Panel A of Table \ref{tab:choices}. The sample is 192 monthly cross-sections from January 2010 through December 2025, excluding financial firms (SIC 6000--6999), restricted to firms held out of every model's training sample.
\vspace{12pt}
~

\begin{center}
\includegraphics[width=\linewidth]{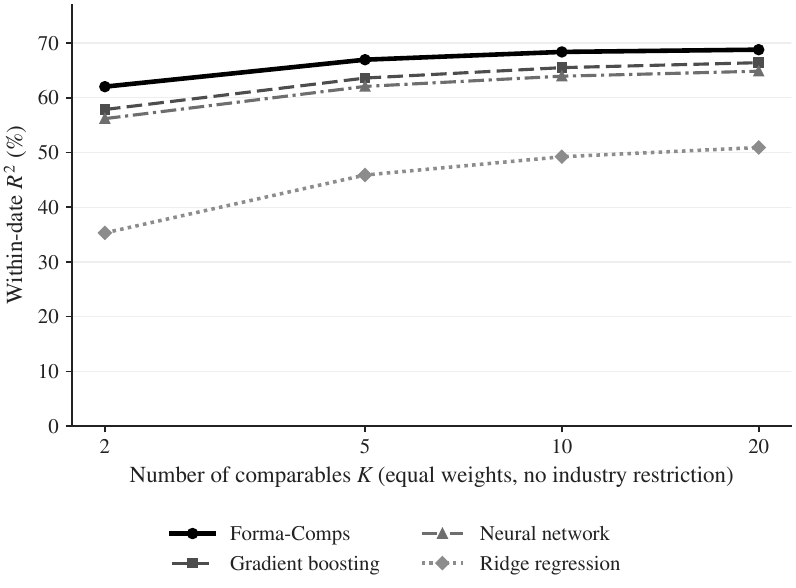}
\end{center}
\end{figure}

Table~\ref{tab:choices} examines how many comps to use, how to weight them, and which multiple to use. We find that accuracy increases with $K$ for every method (Panel A and Figure~\ref{fig:k}), but the gains are small after $K=10$. \textsc{Forma-Comps} achieves most of the gain by $K=5$, with an $R^2$ of 67.0\% compared to 68.8\% at $K=20$. With five comps, \textsc{Forma-Comps} is at least as accurate as any other method with 20, and with two comps (62.0\%) it is more accurate than the \cite{geertsema2023relative} GBM.

Alternatives to the equal-weighted mean improve the $R^2$ of any method by at most 0.4pp (Panel B). For \textsc{Forma-Comps}, weighting by inverse distance, taking the median, or trimming the mean changes the $R^2$ by 0.2pp or less. Inverse-distance weights reduce the $R^2$ of ridge regression by 14.8pp and of gradient boosting by 8.1pp because they vastly overweight a few comps with extremely close predicted multiples.

On the firm-months for which all four multiples are defined (Panel C), \textsc{Forma-Comps}' median absolute error in implied market equity is 27\% for each multiple, and its mean absolute log errors range from 0.360 to 0.371. This suggests that the differences in $R^2$ across multiples in Table~\ref{tab:accuracy} mainly reflect differences in how much each multiple varies across firms and in the firms for which it is defined, not differences in valuation accuracy. With \textsc{Forma-Comps}, the multiple can therefore be chosen on availability; P/B is defined for 94\% of firm-months and P/E for only 54\%.

\subsection{Valuation gaps and subsequent returns}
\label{subsec:gap}

Table~\ref{tab:gap} examines what happens after \textsc{Forma-Comps} valuations and market prices disagree. Let $g_{it}=\hat{y}_{it}-y_{it}$ be the valuation gap, which is positive when comps value the firm above its market price. The gap can close because the price moves toward the comparables-based valuation or because the valuation moves toward the price. We measure each using Fama-MacBeth regressions of the subsequent log return (Panel A) and the change in the log comparables-based valuation (Panel B) on $g_{it}$, controlling for size, momentum, and short-term reversal. The Panel A slope is the fraction of the gap closed by the price, and the negative of the Panel B slope the fraction closed by the valuation. By construction, the fraction that remains (Panel D) is one minus the two.

We find that firms valued above their market price subsequently earn higher returns. Averaged across multiples, the slope is 0.009 over the next quarter ($t$-statistic 2.91) and 0.029 over the next year ($t$-statistic 2.19). The return closes only 3\% of the gap over a year: a firm valued 50\% above its price, a log gap of 0.41, earns a 1.2pp higher return. The predictability comes from P/B and P/S, while the slopes for P/E and EV/EBITDA are insignificant at both horizons.
Changes in the comparables-based valuation close more of the gap, 17\% within a quarter and 35\% within a year (Panel B). Over a year, most of this comes from the firm's own fundamentals, the denominator of its multiple, which account for 32 of the 35pp (Panel C), although for P/B and P/S changes in the comps' multiples account for about two-fifths. For P/E, a firm whose multiple is low relative to its comps subsequently has lower earnings growth, which closes 52\% of the gap, while its return is unaffected. This is consistent with the market treating part of its earnings as transitory.

Most of the gap that closes therefore closes through the comparables-based valuation moving toward the price. This suggests that prices anticipate changes in fundamentals that are not yet in the financial statements, so a valuation gap mostly reflects information the comps omit rather than mispricing. The rest of the gap is long-lived, with coefficients relating subsequent to initial gaps of 0.824 after a quarter and 0.625 after a year (Panel D), which suggests that much of what \textsc{Forma-Comps} leaves unexplained is firm-specific.

\section{Conclusion}
\label{sec:conclusion}
Comparable firms identified using financial similarity measures, especially from deep learning models such as \textsc{Forma-Comps}, produce more accurate valuations than those identified using industry-based heuristics. Deep learning models rarely pick comps from the same industry, and requiring them to substantially hurts valuation accuracy. Forcing them to ignore industry altogether, on the other hand, has almost no effect. 

Given this evidence, analysts conducting relative valuation should broaden their search for comparable firms from firms in the same industry to financially-similar firms identified by purpose-trained models such as \textsc{Forma-Comps} -- and not those identified by LLMs.

\clearpage 
\singlespacing

\bibliographystyle{chicago}
\bibliography{cites}

\clearpage
\singlespacing

\clearpage

\clearpage

\clearpage

\begin{figure}[ht!]
    \caption{Comparables Chosen by Large Language Models}
    \label{fig:llm}
This figure compares the comparables chosen by large language models with those of the other methods. Each language model receives the target firm's last 12 quarters of anonymized financial statements and its industry, and lists 40 U.S. public companies as comparables, ranked from most to least comparable; its valuation is the average multiple of the first $K$ listed firms, with $K$ chosen separately for each multiple from 2, 5, 10, and 20. Panel A shows the within-date $R^2$ of the log valuation multiple, in percent and averaged across P/B, P/E, P/S, and EV/EBITDA. Panel B shows the fraction of comparables in the target firm's GICS industry (level 3). Because 2025 precedes every language model's knowledge cutoff, the LLM results in Panel A reflect an in-sample upper bound rather than an out-of-sample test; Panel C quantifies this look-ahead exposure by showing the fraction of target firms each language model correctly identifies by name from the same anonymized statements. The sample is 8,424 firm-months from January through December 2025 of 751 firms, excluding financial firms (SIC 6000--6999), restricted to firms held out of every model's training sample with at least four quarters of financial statements in the \textsc{Forma} data and a comparables list from every language model.
\vspace{12pt}
~

\begin{center}
\includegraphics[width=\linewidth]{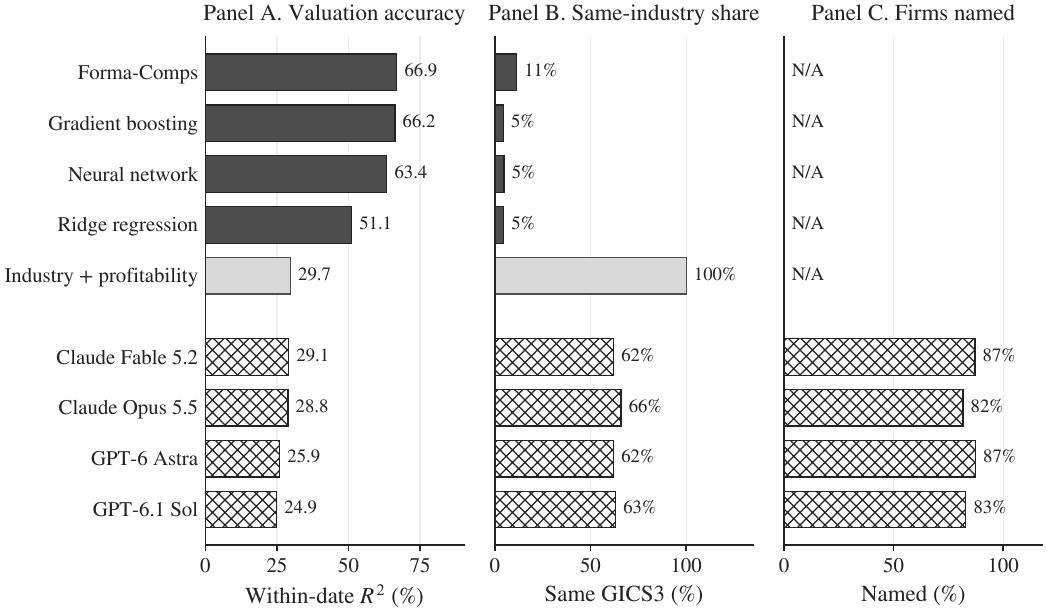}
\end{center}
\end{figure}

\clearpage

\clearpage

\clearpage

\clearpage

\begin{table}[ht!]
    \caption{Valuation Accuracy by Method and Multiple}
    \label{tab:accuracy}
{\small This table presents the out-of-sample accuracy of each relative valuation method. Where a method does not value a firm-month, we substitute the median log multiple of the other firms in its GICS3 industry, or a coarser fallback when needed, so every method is scored on the same firm-months. Panel A reports, in percent, the time-series average of monthly cross-sectional $R^2$s of the log multiple, with optimal $K$ and industry restriction chosen separately for each multiple; for the Industry mean and Industry + rows, the comparables are restricted to the target firm's GICS3 industry (level 3). ``Coverage'' is the fraction of firm-months a method values itself, and ``Own rows $R^2$'' its $R^2$ on those firm-months. Panel B reports the median absolute error in implied market equity (enterprise value for EV/EBITDA), $|\exp(\hat{y}_{it} - y_{it}) - 1|$. Panel C reports the number of firm-months and firms for each multiple and, in the Average column, with any of the four multiples. $^{\dagger}$ denotes a method that values the firm directly. \textsc{Forma-Comps} and the neural network are each a five-seed ensemble. The average monthly $R^2$ of \textsc{Forma-Comps} exceeds that of every other method for every multiple at the 1\% level, based on Newey-West standard errors with six lags. The sample is 192 monthly cross-sections from January 2010 through December 2025, excluding financial firms (SIC 6000--6999), restricted to firms held out of every model's training sample.\par}
\vspace{-4pt}

\begin{center}
\scriptsize\renewcommand{\arraystretch}{0.95}
\setlength{\tabcolsep}{3pt}
\begin{tabular}{lccccccc}
\toprule
 & P/B & P/E & P/S & \begin{tabular}[b]{@{}c@{}}EV/ \\ EBITDA\end{tabular} & \begin{tabular}[b]{@{}c@{}}Average\end{tabular} & \begin{tabular}[b]{@{}c@{}}Coverage\end{tabular} & \begin{tabular}[b]{@{}c@{}}Own rows \\ $R^2$\end{tabular} \\
\midrule
\multicolumn{8}{l}{Panel A. Within-date $R^2$ (\%)} \\
\multicolumn{8}{l}{\textit{Practitioner and literature comparables}} \\
\hspace{1em}Industry median & 10.0 & 7.0 & 31.7 & 10.0 & 14.7 & 100\% & 14.7 \\
\hspace{1em}Industry mean & 10.3 & 7.1 & 32.0 & 11.4 & 15.2 & 100\% & 15.3 \\
\hspace{1em}Industry + size & 13.4 & 7.5 & 33.5 & 11.5 & 16.5 & 100\% & 16.6 \\
\hspace{1em}Industry + profitability & 22.4 & 33.0 & 53.3 & 21.5 & 32.5 & 96\% & 33.8 \\
\hspace{1em}Industry + sales growth & 12.3 & 7.2 & 34.6 & 11.6 & 16.4 & 91\% & 17.0 \\
\hspace{1em}Text-based peers (TNIC) & 16.4 & 11.4 & 39.2 & 14.0 & 20.2 & 90\% & 21.1 \\
\hspace{1em}Text-based peers (ETNIC) & 17.4 & 12.8 & 40.3 & 15.6 & 21.5 & 90\% & 22.6 \\
\hspace{1em}Warranted multiple (Bhojraj--Lee) & 15.2 & 7.7 & 47.2 & 17.7 & 22.0 & 88\% & 23.0 \\
\hspace{1em}Gradient boosting (Geertsema--Lu)$^{\dagger}$ & 51.9 & 44.3 & 78.3 & 51.5 & 56.5 & 100\% & 56.5 \\
\multicolumn{8}{l}{\textit{Complete financials and machine learning}} \\
\hspace{1em}Ridge regression & 49.3 & 41.2 & 71.5 & 41.7 & 50.9 & 100\% & 51.0 \\
\hspace{1em}Neural network & 57.1 & 66.0 & 78.2 & 58.1 & 64.9 & 100\% & 64.9 \\
\hspace{1em}Gradient boosting & 59.5 & 67.5 & 79.3 & 59.5 & 66.4 & 100\% & 66.5 \\
\hspace{1em}\textbf{\textsc{Forma-Comps}} & \textbf{62.5} & \textbf{69.5} & \textbf{80.6} & \textbf{62.5} & \textbf{68.8} & \textbf{100\%} & \textbf{68.9} \\
\midrule
\multicolumn{8}{l}{Panel B. Median absolute valuation error} \\
\multicolumn{8}{l}{\textit{Practitioner and literature comparables}} \\
\hspace{1em}Industry median & 52\% & 40\% & 61\% & 34\% & 47\% &  &  \\
\hspace{1em}Industry mean & 53\% & 42\% & 62\% & 36\% & 48\% &  &  \\
\hspace{1em}Industry + size & 52\% & 43\% & 61\% & 35\% & 48\% &  &  \\
\hspace{1em}Industry + profitability & 47\% & 38\% & 50\% & 33\% & 42\% &  &  \\
\hspace{1em}Industry + sales growth & 53\% & 42\% & 59\% & 35\% & 47\% &  &  \\
\hspace{1em}Text-based peers (TNIC) & 52\% & 42\% & 59\% & 35\% & 47\% &  &  \\
\hspace{1em}Text-based peers (ETNIC) & 51\% & 41\% & 57\% & 34\% & 46\% &  &  \\
\hspace{1em}Warranted multiple (Bhojraj--Lee) & 50\% & 43\% & 54\% & 34\% & 45\% &  &  \\
\hspace{1em}Gradient boosting (Geertsema--Lu)$^{\dagger}$ & 38\% & 32\% & 37\% & 26\% & 33\% &  &  \\
\multicolumn{8}{l}{\textit{Complete financials and machine learning}} \\
\hspace{1em}Ridge regression & 41\% & 35\% & 40\% & 29\% & 36\% &  &  \\
\hspace{1em}Neural network & 37\% & 30\% & 35\% & 25\% & 32\% &  &  \\
\hspace{1em}Gradient boosting & 36\% & 29\% & 34\% & 24\% & 31\% &  &  \\
\hspace{1em}\textbf{\textsc{Forma-Comps}} & \textbf{33\%} & \textbf{28\%} & \textbf{33\%} & \textbf{23\%} & \textbf{29\%} & \textbf{} & \textbf{} \\
\midrule
\multicolumn{8}{l}{Panel C. Sample (held-out firms; Average column: any of the four multiples)} \\
\hspace{1em}Firm-months & 117,668 & 67,486 & 109,639 & 80,862 & 124,657 &  &  \\
\hspace{1em}Firms & 1,364 & 914 & 1,226 & 926 & 1,392 &  &  \\
\bottomrule
\end{tabular}

\end{center}
\end{table}

\clearpage

\begin{table}[ht!]
    \caption{Valuation Accuracy by Firm Characteristics}
    \label{tab:buckets}
This table presents the within-date $R^2$ of the log valuation multiple, in percent and averaged across the four multiples, within subsamples of firm-months. Within each subsample, $R^2$ is one minus the total squared valuation error divided by the total within-month variance of the log multiple. Panel A splits firm-months by firm tenure, the number of quarters from the firm's first Compustat quarter to the valuation date. Panel B splits firm-months into terciles of CRSP market equity within each month. Panel C splits firm-months by the number of the 78 financial statement items the firm reports in the matched fiscal quarter. The first column reports each subsample's share of panel firm-months. The sample is 192 monthly cross-sections from January 2010 through December 2025, excluding financial firms (SIC 6000--6999), restricted to firms held out of every model's training sample.
\vspace{12pt}
~

\begin{center}
\footnotesize
\setlength{\tabcolsep}{3pt}
\begin{tabular}{lccccccc}
\toprule
 & \begin{tabular}[b]{@{}c@{}}Share of \\ firm-months\end{tabular} & \begin{tabular}[b]{@{}c@{}}Industry \\ median\end{tabular} & \begin{tabular}[b]{@{}c@{}}Industry + \\ profitability\end{tabular} & \begin{tabular}[b]{@{}c@{}}Text-based \\ peers\end{tabular} & \begin{tabular}[b]{@{}c@{}}Gradient \\ boosting\end{tabular} & \begin{tabular}[b]{@{}c@{}}Neural \\ network\end{tabular} & \begin{tabular}[b]{@{}c@{}}\textbf{\textsc{Forma-}} \\ \textbf{\textsc{Comps}}\end{tabular} \\
\midrule
\multicolumn{8}{l}{Panel A. Firm tenure: quarters since the firm's first Compustat quarter} \\
\hspace{1em}Under 4 quarters & 1\% & $-$7.9 & $-$7.9 & 0.7 & 41.0 & 39.0 & \textbf{43.4} \\
\hspace{1em}4 to 11 quarters & 9\% & 6.3 & 22.3 & 17.1 & 62.6 & 60.8 & \textbf{64.2} \\
\hspace{1em}12 quarters or more & 90\% & 15.2 & 33.9 & 20.1 & 67.1 & 65.4 & \textbf{69.4} \\
\midrule
\multicolumn{8}{l}{Panel B. Size: terciles of market equity within month} \\
\hspace{1em}Small & 33\% & 5.1 & 24.9 & 9.5 & 61.4 & 59.1 & \textbf{64.2} \\
\hspace{1em}Medium & 33\% & 19.1 & 36.4 & 23.5 & 68.6 & 67.2 & \textbf{69.5} \\
\hspace{1em}Large & 33\% & 4.8 & 23.3 & 15.7 & 62.8 & 61.9 & \textbf{66.8} \\
\midrule
\multicolumn{8}{l}{Panel C. Reporting: how many of the 78 accounts the firm reports} \\
\hspace{1em}Fewer than 73 accounts & 18\% & 16.2 & 31.7 & 17.5 & 66.5 & 64.0 & \textbf{67.6} \\
\hspace{1em}73 to 75 accounts & 45\% & 16.6 & 34.6 & 21.7 & 67.6 & 66.2 & \textbf{70.1} \\
\hspace{1em}76 or more accounts & 37\% & 10.0 & 29.4 & 17.9 & 64.6 & 63.0 & \textbf{67.2} \\
\bottomrule
\end{tabular}

\end{center}
\end{table}

\clearpage

\begin{table}[ht!]
    \caption{Industry versus Financial Comparables}
    \label{tab:industry}
This table presents each method's within-date $R^2$ of the log valuation multiple, in percent and averaged across the four multiples, when its comparables are unrestricted and when they must share the target firm's GICS sector (GICS1), industry group (GICS2), industry (GICS3), or sub-industry (GICS4), using each method's largest number of comparables ($K=20$). GICS codes are as of each month, from Compustat's historical GICS file. The industry mean uses every firm in the industry-month cell, so its unrestricted value is the market mean. ``Loss from GICS3'' is the unrestricted $R^2$ minus the $R^2$ with comparables restricted to the same GICS industry, in percentage points. ``Comps in same GICS3'' is the fraction of the unrestricted comparables that share the target firm's GICS industry, averaged across months and then across multiples. The ``Random firm'' row reports this fraction for a firm drawn at random from the same month. The final group of rows reports the methods that use the complete financial statements retrained without any industry input. $^{\dagger}$ The retrained \textsc{Forma-Comps} also has a different random initialization. The sample is 192 monthly cross-sections from January 2010 through December 2025, excluding financial firms (SIC 6000--6999), restricted to firms held out of every model's training sample.
\vspace{12pt}
~

\begin{center}
\scriptsize
\setlength{\tabcolsep}{4pt}
\begin{tabular}{lccccccc}
\toprule
 & \begin{tabular}[b]{@{}c@{}}No \\ restriction\end{tabular} & \begin{tabular}[b]{@{}c@{}}Same \\ GICS1\end{tabular} & \begin{tabular}[b]{@{}c@{}}Same \\ GICS2\end{tabular} & \begin{tabular}[b]{@{}c@{}}Same \\ GICS3\end{tabular} & \begin{tabular}[b]{@{}c@{}}Same \\ GICS4\end{tabular} & \begin{tabular}[b]{@{}c@{}}Loss from \\ GICS3\end{tabular} & \begin{tabular}[b]{@{}c@{}}Comps in \\ same GICS3\end{tabular} \\
\midrule
\multicolumn{8}{l}{\textit{Practitioner and literature comparables}} \\
\hspace{1em}Industry mean & --- & --- & --- & 15.2 & --- & --- & 100\% \\
\hspace{1em}Industry + size & --- & --- & --- & 16.5 & --- & --- & 100\% \\
\hspace{1em}Industry + profitability & --- & --- & --- & 28.1 & --- & --- & 100\% \\
\hspace{1em}Industry + sales growth & --- & --- & --- & 16.4 & --- & --- & 100\% \\
\hspace{1em}Text-based peers (TNIC) & 20.1 & 18.2 & 17.9 & 17.2 & 16.9 & 3.0 & 47\% \\
\hspace{1em}Text-based peers (ETNIC) & 21.5 & 19.3 & 18.8 & 17.9 & 17.4 & 3.6 & 48\% \\
\hspace{1em}Warranted multiple (Bhojraj--Lee) & 17.7 & 21.0 & 21.8 & 21.1 & 20.4 & $-$3.4 & 5\% \\
\multicolumn{8}{l}{\textit{Complete financials and machine learning}} \\
\hspace{1em}Ridge regression & 50.9 & 50.3 & 48.2 & 41.4 & 32.4 & 9.5 & 5\% \\
\hspace{1em}Neural network & 64.9 & 61.5 & 57.4 & 47.1 & 35.7 & 17.8 & 5\% \\
\hspace{1em}Gradient boosting & 66.4 & 63.0 & 59.0 & 48.4 & 36.5 & 18.0 & 4\% \\
\hspace{1em}\textbf{\textsc{Forma-Comps}} & \textbf{68.8} & \textbf{64.8} & \textbf{60.4} & \textbf{49.2} & \textbf{37.0} & \textbf{19.6} & \textbf{11\%} \\
\multicolumn{8}{l}{\textit{Retrained without any industry input}} \\
\hspace{1em}Ridge regression, no industry dummies & 50.5 & 50.0 & 48.3 & 41.5 & 32.4 & 9.1 & 5\% \\
\hspace{1em}Neural network, no industry dummies & 64.7 & 61.4 & 57.2 & 47.0 & 35.6 & 17.7 & 5\% \\
\hspace{1em}Gradient boosting, no industry dummies & 67.0 & 63.4 & 59.2 & 48.5 & 36.5 & 18.5 & 4\% \\
\hspace{1em}\textbf{\textsc{Forma-Comps}, no industry input$^{\dagger}$} & \textbf{69.1} & \textbf{65.0} & \textbf{60.5} & \textbf{49.2} & \textbf{37.0} & \textbf{19.9} & \textbf{11\%} \\
\midrule
\hspace{1em}Random firm & & & & & & & 3\% \\
\bottomrule
\end{tabular}

\end{center}
\end{table}

\clearpage

\begin{table}[ht!]
    \caption{Number of Comparables, Weighting, and Choice of Multiple}
    \label{tab:choices}
This table presents valuation accuracy under alternative implementation choices, with no industry restriction on comparables. Panel A reports the within-date $R^2$ of the log valuation multiple, in percent and averaged across the four multiples, for different numbers of equally weighted comparables $K$. Panel B reports the within-date $R^2$ when the $K=20$ comparables are combined using equal weights; weights proportional to the inverse squared distance in each method's similarity space; the median multiple; or a trimmed mean that drops the two highest and two lowest of the 20 multiples. Panel B $R^2$s are pooled across months on the firm-months each method values itself. Panel C reports, for \textsc{Forma-Comps} and each multiple, ``Available,'' the fraction of held-out firm-months with any of the four multiples at which this multiple is defined, and the errors in implied market equity on the firm-months at which all four multiples are defined: the mean absolute and root-mean-square log error, $\log(\widehat{\mathit{ME}}_{it} / \mathit{ME}_{it})$, and the median absolute error, $|\widehat{\mathit{ME}}_{it} / \mathit{ME}_{it} - 1|$. For EV/EBITDA, implied market equity is the implied enterprise value less net debt. Log errors below $-3$ are set to $-3$, which affects less than 0.1\% of EV/EBITDA firm-months and at most 0.1\% of the other multiples'. The sample is 192 monthly cross-sections from January 2010 through December 2025, excluding financial firms (SIC 6000--6999), restricted to firms held out of every model's training sample.
\vspace{12pt}
~

\begin{center}
\footnotesize
\begin{tabular}{lcccc}
\toprule
 & Ridge regression & Neural network & Gradient boosting & \textbf{\textsc{Forma-Comps}} \\
\midrule
\multicolumn{5}{l}{Panel A. Number of comparables $K$ (within-date $R^2$, \%; equal weights, no industry restriction)} \\
\hspace{1em}$K = 2$ & 35.3 & 56.2 & 57.9 & \textbf{62.0} \\
\hspace{1em}$K = 5$ & 45.9 & 62.1 & 63.6 & \textbf{67.0} \\
\hspace{1em}$K = 10$ & 49.2 & 64.0 & 65.5 & \textbf{68.4} \\
\hspace{1em}$K = 20$ & 50.9 & 64.9 & 66.4 & \textbf{68.8} \\
\midrule
\multicolumn{5}{l}{Panel B. Weighting of the $K = 20$ comparables (within-date $R^2$, \%)} \\
\hspace{1em}Equal weights & 51.1 & 65.0 & 66.6 & \textbf{68.9} \\
\hspace{1em}Inverse distance & 36.3 & 64.7 & 58.6 & \textbf{69.1} \\
\hspace{1em}Median & 51.2 & 65.0 & 66.8 & \textbf{68.9} \\
\hspace{1em}Trimmed mean & 51.5 & 65.2 & 66.9 & \textbf{69.1} \\
\midrule
\multicolumn{5}{l}{Panel C. Which multiple: \textsc{Forma-Comps}} \\
 & \begin{tabular}[b]{@{}c@{}}Available\end{tabular} & \begin{tabular}[b]{@{}c@{}}Mean abs. \\ log error\end{tabular} & \begin{tabular}[b]{@{}c@{}}RMS \\ log error\end{tabular} & \begin{tabular}[b]{@{}c@{}}Median \\ abs.\ error\end{tabular} \\
\hspace{1em}P/B & 94\% & 0.361 & 0.491 & 27\% \\
\hspace{1em}P/E & 54\% & 0.371 & 0.513 & 27\% \\
\hspace{1em}P/S & 88\% & 0.360 & 0.484 & 27\% \\
\hspace{1em}EV/EBITDA & 65\% & 0.360 & 0.491 & 27\% \\
\bottomrule
\end{tabular}

\end{center}
\end{table}

\clearpage

\begin{table}[ht!]
    \caption{Convergence of Prices and Comparables Valuations}
    \label{tab:gap}
This table presents Fama-MacBeth regressions on the \textsc{Forma-Comps} valuation gap, $g_{it} = \log V_{it} - \log P_{it} = \hat{y}_{it} - y_{it}$, the predicted minus the actual log multiple. Dependent variables are measured over the next quarter ($h=3$ months) or the next year ($h=12$ months). Panel A reports slopes for the log stock return, $\Delta \log P$. Panel B reports slopes for the change in the comparables valuation, $\Delta \log V$. Panel C decomposes the Panel B slopes into the change in the comparables' multiple, $\Delta \hat{y}$, and the change in the firm's own fundamentals, $\Delta \log D = \Delta \log P - \Delta y$, where $D$ is the multiple's denominator. Panel D reports the slope of $g_{t+h}$ on $g_t$. Every regression controls for log market equity, the return over months $t-12$ through $t-2$, and the month-$t$ return. ``Average'' averages the four multiples' monthly slopes before testing. Returns are CRSP log total returns over months $t+1$ through $t+h$, including delisting returns, with a missing performance-related delisting return set to $-30\%$ \citep{shumway1997}. $t$-statistics based on Newey-West standard errors with $h$ lags are in parentheses. $^{***}$, $^{**}$, and $^{*}$ indicate significance at the 1\%, 5\%, and 10\% levels, respectively. The sample is the firm-months from January 2010 through December 2025, excluding financial firms (SIC 6000--6999) and restricted to firms held out of every model's training sample, that \textsc{Forma-Comps} values itself, with a return, an actual multiple, and a comparables valuation at both $t$ and $t+h$; all panels use the same firm-months.
\vspace{12pt}
~

\begin{center}
\footnotesize
\begin{tabular}{lccccc}
\toprule
 & P/B & P/E & P/S & \begin{tabular}[b]{@{}c@{}}EV/ \\ EBITDA\end{tabular} & Average \\
\midrule
\multicolumn{6}{l}{Panel A. Next-period log return, $\Delta \log P$ (share of the gap the market closes)} \\
\hspace{1em}1 quarter & 0.013$^{***}$ & 0.000 & 0.017$^{***}$ & 0.006 & 0.009$^{***}$ \\
 & (2.90) & (0.15) & (4.69) & (1.49) & (2.91) \\
\hspace{1em}1 year & 0.043$^{**}$ & $-$0.001 & 0.066$^{***}$ & 0.008 & 0.029$^{**}$ \\
 & (2.45) & ($-$0.08) & (4.81) & (0.56) & (2.19) \\
\midrule
\multicolumn{6}{l}{Panel B. Change in the comps valuation, $\Delta \log V$ (minus the share the valuation closes)} \\
\hspace{1em}1 quarter & $-$0.168$^{***}$ & $-$0.181$^{***}$ & $-$0.118$^{***}$ & $-$0.201$^{***}$ & $-$0.167$^{***}$ \\
 & ($-$32.01) & ($-$21.27) & ($-$23.57) & ($-$21.63) & ($-$37.81) \\
\hspace{1em}1 year & $-$0.354$^{***}$ & $-$0.363$^{***}$ & $-$0.295$^{***}$ & $-$0.374$^{***}$ & $-$0.346$^{***}$ \\
 & ($-$26.54) & ($-$36.22) & ($-$18.78) & ($-$24.83) & ($-$34.26) \\
\midrule
\multicolumn{6}{l}{Panel C. Components of $\Delta \log V$: comps multiple $\Delta \hat{y}$ and fundamentals $\Delta \log D$} \\
\hspace{1em}Comps multiple, 1 quarter & $-$0.074$^{***}$ & $-$0.008 & $-$0.085$^{***}$ & $-$0.042$^{***}$ & $-$0.053$^{***}$ \\
 & ($-$13.62) & ($-$0.84) & ($-$16.99) & ($-$6.78) & ($-$12.76) \\
\hspace{1em}Fundamentals, 1 quarter & $-$0.093$^{***}$ & $-$0.173$^{***}$ & $-$0.033$^{***}$ & $-$0.158$^{***}$ & $-$0.114$^{***}$ \\
 & ($-$13.47) & ($-$11.14) & ($-$5.47) & ($-$12.90) & ($-$17.23) \\
\hspace{1em}Comps multiple, 1 year & $-$0.140$^{***}$ & 0.159$^{***}$ & $-$0.131$^{***}$ & 0.012 & $-$0.025$^{***}$ \\
 & ($-$9.25) & (8.61) & ($-$7.13) & (1.18) & ($-$2.82) \\
\hspace{1em}Fundamentals, 1 year & $-$0.213$^{***}$ & $-$0.521$^{***}$ & $-$0.164$^{***}$ & $-$0.386$^{***}$ & $-$0.321$^{***}$ \\
 & ($-$11.10) & ($-$20.93) & ($-$7.19) & ($-$20.03) & ($-$23.46) \\
\midrule
\multicolumn{6}{l}{Panel D. Persistence of the gap, $g_{t+h}$ on $g_t$} \\
\hspace{1em}1 quarter & 0.819$^{***}$ & 0.819$^{***}$ & 0.865$^{***}$ & 0.794$^{***}$ & 0.824$^{***}$ \\
 & (160.60) & (90.89) & (154.18) & (82.67) & (171.91) \\
\hspace{1em}1 year & 0.603$^{***}$ & 0.638$^{***}$ & 0.639$^{***}$ & 0.618$^{***}$ & 0.625$^{***}$ \\
 & (36.99) & (50.03) & (38.55) & (40.45) & (53.33) \\
\bottomrule
\end{tabular}

\end{center}
\end{table}

\clearpage

\appendix
\setcounter{table}{0}
\renewcommand{\thetable}{A\arabic{table}}
\renewcommand{\theHtable}{A\arabic{table}}
\setcounter{equation}{0}
\renewcommand{\theequation}{A\arabic{equation}}
\renewcommand{\theHequation}{A\arabic{equation}}

\section{Technical Appendix: Data, Models and Hyperparameters}
\label{app:technical}

Section~\ref{app:notation} fixes notation, Section~\ref{app:data} describes the data, Section~\ref{app:panel} gives the specification of the evaluation sample, Section~\ref{app:metrics} the metrics, and Section~\ref{app:estimator} the comparables estimator. Sections~\ref{app:baselines} and~\ref{app:learned} describe the baselines and the learned methods including \textsc{Forma-Comps}, Section~\ref{app:ensemble} the seed ensembles, Section~\ref{app:noind} the no-industry ablation, Section~\ref{app:llm} the language-model exercise, Section~\ref{app:selection} how hyperparameters were determined, and Section~\ref{app:repro} reproducibility.

\subsection{Notation}
\label{app:notation}

Write $y_{it}$ for the natural logarithm of one of the four multiples for firm $i$ in month $t$. A comparables method forms a set $\mathcal{N}_{K}(i,t)$ of comparable firms (comps) and predicts
\begin{equation}
\hat{y}_{it} \;=\; \frac{1}{|\mathcal{N}_{K}(i,t)|}\sum_{j \in \mathcal{N}_{K}(i,t)} y_{jt},
\label{eq:app_knn}
\end{equation}
where $|\mathcal{N}_{K}(i,t)|=K$ unless fewer than $K$ eligible comps exist (for example under an industry restriction), in which case it is the number available. The comps' outcomes $y_{jt}$ are the winsorized log multiples of Section~\ref{app:target}. Methods differ only in how the comp set is chosen. The exceptions are the industry median and the industry mean, which use every other firm in the industry-month cell, and the gradient boosting of \citet{geertsema2023relative}, which values each firm directly from a fitted function and is flagged in the tables (Section~\ref{app:gl}).

\subsection{Data}
\label{app:data}

\subsubsection{Sources}
\label{app:sources}

The analysis combines the following sources. Prices and returns come from the Center for Research in Security Prices (CRSP) monthly stock file, accessed through Wharton Research Data Services (WRDS). Accounting data are the Compustat North America quarterly fundamentals file (\texttt{comp.fundq}, industrial format, standardized data, consolidated, domestic population source). Firms are linked across the two databases with the CRSP-Compustat Merged (CCM) link table, retaining the primary links of types LU and LC (linkprim P or C) and keeping a Compustat quarter only when its fiscal period-end falls inside the link's valid dates. The original filing date of each 10-Q and 10-K is taken from the Compustat filing-date table (\texttt{comp.co\_filedate}); amended filings are ignored. Industry codes are the NAICS and SIC codes in the Compustat company file, the historical GICS codes in Compustat's historical GICS file (\texttt{comp.co\_hgic}, from 30 June 1999), the historical CRSP SIC code (\texttt{crsp.msenames}) and the CRSP share code.

The machine-learning inputs are \textsc{Forma}'s tuple and tabular features, built from the same Compustat extraction as the targets so that the features and the targets come from one data vintage. Three further data sets feed the baselines: the I/B/E/S long-term growth forecasts and their CRSP link (for the \citet{bhojraj2002my} replication), the WRDS Financial Ratios Suite (for the \citet{geertsema2023relative} replication), and the Hoberg-Phillips text-based network files, TNIC-All and ETNIC-All. The return tests reported in the paper use a CRSP monthly return series that includes delisting returns; a missing delisting return of a performance-related delisting is set to $-30\%$ following \citet{shumway1997}, and a window that contains a delisting earns zero return after it.

\subsubsection{Vintage}
\label{app:vintage}

Through December 2024 the raw panels are a single WRDS pull taken in late September 2025 (Compustat: 1,708,447 firm-quarters with fiscal period-ends from January 1970 to December 2024; CRSP monthly file: 4,571,298 firm-months from January 1970 to December 2024). CRSP stopped updating its legacy monthly tables after December 2024 and now publishes only the CIZ format. The 2025 data are therefore spliced on from the CIZ tables and mapped back to the legacy definitions: the price is set to missing when the last trade predates the month-end, negative bid/ask midpoints are converted to positive prices, volume is expressed in the legacy units of round lots, and the return follows the legacy definition (missing after a stale price or an unpriced month). For continuing securities the legacy SIC code is retained after 2024, and only newly listed securities take the CIZ code. The legacy rows are untouched, so the splice leaves every pre-2025 observation unchanged. The sample ends in December 2025. The Hoberg-Phillips text networks are available only through year 2023; the 2025 valuation months read year 2023, which is an exception to the lag rule described in Section~\ref{app:tnic}.

\subsubsection{Valuation multiples}
\label{app:multiples}

Table~\ref{tab:app_multiples} defines the four multiples. Market capitalization is a company-level concept. For a company with several share classes, price times shares outstanding is summed across the company's ordinary common share classes in the month, and one observation per company-month is kept, attached to the primary CCM-linked class (or, failing that, the largest linked class). Enterprise value adds net debt to market capitalization, where debt is the sum of debt in current liabilities, long-term debt and preferred stock, and cash is cash and short-term investments; a missing component is treated as zero, so a firm that reports none of the three items has zero debt. Denominators that are flows (earnings, sales, EBITDA) are trailing sums of four consecutive fiscal quarters. The sum is undefined, and the observation is dropped, if any of the four quarters is missing, if the history is shorter than four quarters, or if a fiscal-year change or a duplicate quarter breaks the sequence. A flow is never annualized from fewer than four quarters. A multiple is retained only when its denominator is strictly positive, so loss-making firms drop out of the P/E, P/S (rarely) and EV/EBITDA samples and firms with negative book equity drop out of the P/B sample. Compustat quarters reported in Canadian dollars are converted to US dollars at Compustat's quarterly exchange rate; a Canadian-dollar quarter with no rate is dropped.

\begin{table}[htbp]
\caption{Valuation Multiples}
\label{tab:app_multiples}
{\small This table presents the numerator and denominator of each multiple, with the Compustat item behind the denominator. Market capitalization is the company-level value (price times shares outstanding summed over ordinary common share classes). Enterprise value is market capitalization plus debt in current liabilities, long-term debt and preferred stock, less cash and short-term investments. Flow denominators are sums over the four most recent consecutive fiscal quarters. The dependent variable in every method is the natural logarithm of the multiple. Observations with a missing, short, non-consecutive or non-positive denominator are excluded.\par}
\vspace{6pt}
\centering
\small
\begin{tabular}{llp{6.2cm}l}
\toprule
Multiple & Numerator & Denominator & Compustat item \\
\midrule
P/B       & Market capitalization & Book equity (latest quarter)        & \texttt{ceqq} \\
P/E       & Market capitalization & Net income (trailing four quarters) & \texttt{niq}  \\
P/S       & Market capitalization & Sales (trailing four quarters)      & \texttt{saleq} \\
EV/EBITDA & Enterprise value      & Operating income before depreciation (trailing four quarters) & \texttt{oibdpq} \\
\bottomrule
\end{tabular}
\end{table}

\subsubsection{Financial statement items}
\label{app:items}

The machine learning methods of Section~\ref{subsec:ml} use the 78 quarterly financial statement items of Table~\ref{tab:app_items}: 72 Compustat items and six simple aggregates computed from them. Cash flow statement items, which firms report year-to-date, are converted to quarterly flows. The transformation applied to each item is given in Section~\ref{app:formacomps}, and the fixed-length feature vector built from the items for the fitted-value methods in Section~\ref{app:ridge}.

\begin{table}[htbp]
\caption{Financial Statement Items}
\label{tab:app_items}
{\small This table lists the 78 quarterly financial statement items used as inputs by the machine learning methods, by Compustat code (the codes of computed items are ours). $^{*}$ denotes an item computed from other items: gross profit (revenue less cost of goods sold), SG\&A less R\&D, other assets less intangibles, working capital (current assets less current liabilities), other liabilities less long-term deferred revenue, and free cash flow (operating cash flow less capital expenditures).\par}
\vspace{6pt}
\centering
\scriptsize
\setlength{\tabcolsep}{4pt}
\begin{tabular}{llll}
\toprule
Code & Item & Code & Item \\
\midrule
\multicolumn{2}{l}{\textit{Income statement}} & \texttt{drcq} & Deferred revenue, current \\
\texttt{revtq} & Revenue & \texttt{lcoq} & Other current liabilities \\
\texttt{cogsq} & Cost of goods sold & \texttt{lctq} & Total current liabilities \\
\texttt{gpq} & Gross profit$^{*}$ & \texttt{drltq} & Deferred revenue, long-term \\
\texttt{xsgaq} & Selling, general and administrative & \texttt{dlttq} & Long-term debt \\
\texttt{xsgaq\_ex\_rd} & SG\&A excluding R\&D$^{*}$ & \texttt{txditcq} & Deferred taxes and investment tax credit \\
\texttt{xrdq} & Research and development & \texttt{loq} & Other liabilities \\
\texttt{dpq} & Depreciation and amortization & \texttt{loq\_ex\_dr} & Other liabilities excluding deferred revenue$^{*}$ \\
\texttt{stkcoq} & Stock compensation expense & \texttt{ltq} & Total liabilities \\
\texttt{xoprq} & Total operating expenses & \multicolumn{2}{l}{\textit{Balance sheet: equity}} \\
\texttt{oibdpq} & Operating income before depreciation & \texttt{cstkq} & Common stock \\
\texttt{oiadpq} & Operating income after depreciation & \texttt{capsq} & Capital surplus \\
\texttt{xintq} & Interest expense & \texttt{req} & Retained earnings \\
\texttt{nopiq} & Non-operating income & \texttt{acomincq} & Accumulated other comprehensive income \\
\texttt{spiq} & Special items & \texttt{tstkq} & Treasury stock \\
\texttt{piq} & Pre-tax income & \texttt{ceqq} & Common equity \\
\texttt{txtq} & Income tax expense & \texttt{pstkq} & Preferred stock \\
\texttt{miiq} & Noncontrolling interest (income) & \texttt{seqq} & Stockholders' equity \\
\texttt{ibq} & Income before extraordinary items & \texttt{mibtq} & Noncontrolling interests \\
\texttt{xidoq} & Extraordinary items and discontinued operations & \multicolumn{2}{l}{\textit{Cash flow statement}} \\
\texttt{niq} & Net income & \texttt{oancfq} & Operating cash flow \\
\multicolumn{2}{l}{\textit{Balance sheet: assets}} & \texttt{fopoq} & Other operating adjustments \\
\texttt{cheq} & Cash and short-term investments & \texttt{capxq} & Capital expenditures \\
\texttt{rectq} & Receivables & \texttt{fcfq} & Free cash flow$^{*}$ \\
\texttt{invtq} & Inventories & \texttt{ivchq} & Increase in investments \\
\texttt{acoq} & Other current assets & \texttt{aqcq} & Acquisitions \\
\texttt{actq} & Total current assets & \texttt{sivq} & Sale of investments \\
\texttt{ppentq} & Property, plant and equipment, net & \texttt{sppeq} & Sale of property \\
\texttt{dpactq} & Accumulated depreciation & \texttt{ivstchq} & Change in short-term investments \\
\texttt{ppegtq} & Property, plant and equipment, gross & \texttt{ivacoq} & Other investing activities \\
\texttt{gdwlq} & Goodwill & \texttt{ivncfq} & Investing cash flow \\
\texttt{intanoq} & Other intangibles & \texttt{sstkq} & Stock issuance \\
\texttt{intanq} & Total intangible assets & \texttt{prstkcq} & Stock repurchases \\
\texttt{aoq} & Other assets & \texttt{dltisq} & Long-term debt issuance \\
\texttt{aoq\_ex\_intanq} & Other assets excluding intangibles$^{*}$ & \texttt{dltrq} & Long-term debt repayment \\
\texttt{ancq} & Total non-current assets & \texttt{dlcchq} & Change in current debt \\
\texttt{atq} & Total assets & \texttt{dvq} & Dividends paid \\
\texttt{wcapq} & Working capital$^{*}$ & \texttt{txbcofq} & Excess tax benefit of stock options \\
\multicolumn{2}{l}{\textit{Balance sheet: liabilities}} & \texttt{fiaoq} & Other financing activities \\
\texttt{apq} & Accounts payable & \texttt{fincfq} & Financing cash flow \\
\texttt{dlcq} & Debt in current liabilities & \texttt{exreq} & Exchange rate effect on cash \\
\texttt{txpq} & Income taxes payable &  &  \\
\bottomrule
\end{tabular}
\end{table}

\subsubsection{Information timing}
\label{app:timing}

The timing rule restricts when each accounting record may enter the analysis. A fiscal quarter becomes usable at the month-end of the month in which its 10-Q or 10-K was first filed. If no filing record exists, the quarter becomes usable at the month-end four months after its fiscal period-end (five months for a fiscal fourth quarter, reflecting the later 10-K deadline, and for a quarter whose fiscal quarter is unknown). On top of this, no quarter is ever usable earlier than the month-end four months after its fiscal period-end, however early it was filed; this floor keeps the fundamentals of different firms on comparable vintages and follows \citet{gu2020empirical} (the data of \citet{geertsema2023relative} use three months). At each valuation date a firm uses its most recent usable quarter, and both its features and the denominator of its multiple come from that same quarter. The quarter may be at most twelve months old, so a firm that has stopped reporting leaves the sample after a year. The price in the numerator is contemporaneous with the valuation date, while the denominator comes from the latest quarter whose filing date precedes it.

This rule controls the timing of records but not their vintage. The accounting values are those of a single Compustat extraction taken in 2025, applied with original filing dates, so a value that the firm later restated enters with its restated value from the first filing month onward, not the value first reported. The results are therefore not strictly point-in-time. The \textsc{Forma} tuple and tabular features are built from the same extraction, and their normalization statistics (Section~\ref{app:formacomps}) are cross-sectional moments over all firms in the \textsc{Forma} sample, including firms of the held-out fold; they use accounting data of the current and preceding fiscal quarters only, including those of firms whose filing for the quarter comes after the valuation month, and no market values. The cross-sectional imputation of missing tabular features (Section~\ref{app:ridge}) likewise uses all firms in the quarter. Where two or more candidate quarters for a firm-month are ambiguous (two records that disagree on which quarter is the latest), the observation is excluded for every method, and an older clean quarter cannot take the place of an ambiguous latest one.

\subsubsection{Industry classification}
\label{app:industry}

Five industry schemes appear. Restrictions on the comp set, and the industry baselines of Section~\ref{app:conventional}, use the Global Industry Classification Standard (GICS) at four levels: sector (GICS1), industry group (GICS2), industry (GICS3) and sub-industry (GICS4). The codes are Compustat's historical GICS file (WRDS \texttt{comp.co\_hgic}: one record per firm and classification spell, with its sector, industry-group, industry and sub-industry codes and the dates it was in force). The history is point-in-time from 30 June 1999: classification changes are dated and not restated, so a firm carries the code it had in each month and not today's, and the Compustat header code, which holds only the current classification, is not used. Each panel firm-month takes the code of the spell that contains its date, for the firm's Compustat identifier linked through the CRSP-Compustat link active on that date. A GICS code is always eight digits, and level $k$ is its first $2k$ digits. A firm with no spell on a date has no GICS code and no industry-restricted comps, and takes the fallback; 99.5 to 99.98 percent of held-out firm-months have a code, depending on the multiple. The panel's fallback ladder (Section~\ref{app:fallback}) still uses NAICS, from the historical codes in the Compustat company file (\texttt{naicsh}) merged to each quarter as of its date, so that it is independent of the method and of the industry definition under test. Some Compustat records carry short NAICS codes; each level is mapped by a length-aware rule that assigns a code to a level only if it has at least that many digits, so that a three-digit code is never treated as a four-digit industry. A missing NAICS code is not an industry, and a firm without one skips that rung of the ladder. The financial-sector exclusion uses SIC codes 6000 to 6999, applied to either the Compustat SIC code as of the matched quarter or the CRSP SIC code on the name spell containing the date, because the first is missing for many firms. The learned methods that take an industry input use the 48 Fama-French industry indicators (the \texttt{indff48} indicators supplied with \textsc{Forma}'s features). The \citet{geertsema2023relative} replication uses the Fama-French 49-industry code supplied by the Financial Ratios Suite, as in the original, and the \citet{bhojraj2002my} replication uses two-digit SIC anchors, as in the original.

\subsubsection{Construction of the standardized target}
\label{app:target}

The learned methods are trained on a standardized version of each log multiple. Within each calendar quarter, the log multiples are winsorized at the 2.5th and 97.5th percentiles of that quarter's cross-section and then demeaned and divided by the standard deviation of the winsorized values. Standardizing within quarter removes time variation in the market-wide valuation level, so a model trained on the standardized target learns relative valuation within a cross-section, which is the economic content of comparables analysis. Winsorizing limits the influence of the extreme multiples that arise when a denominator is close to zero. For the training labels, the cutoffs and standardization statistics are computed on training-fold firms only (Section~\ref{app:folds}). To turn a fitted market-capitalization label into a similarity key, the standardization is inverted using the statistics of the last training quarter, so no later information enters the key. At prediction time, the comps' log multiples that are averaged in Equation~\eqref{eq:app_knn} are winsorized at the 2.5th and 97.5th percentiles of the calendar quarter's cross-section; the quarter's mean and standard deviation cancel in the average, so only the clipping matters. These cutoffs are computed over every firm in the calendar quarter, including firms of the held-out fold, the valued firm itself and, for the first months of a quarter, the quarter's later months. The realized log multiples used for scoring, and the fallback median, are raw. The clipping touches only the tails of each cross-section.

\subsection{The Evaluation Sample}
\label{app:panel}

\subsubsection{The panel}
\label{app:panelspec}

The evaluation sample is the method-independent panel of Section~\ref{subsec:panel}; this subsection gives its exact specification. For each multiple, the panel contains every (month, firm) observation from January 29, 2010 through December 31, 2025 that has a valid multiple under Sections~\ref{app:multiples} and~\ref{app:timing}, with no requirement that any feature, embedding or text score exist (Table~\ref{tab:app_panel}). The first panel month is the first CRSP month-end of the period held out in the training of the \textsc{Forma} foundation model, so the \textsc{Forma} configuration that \textsc{Forma-Comps} adopts was tuned on earlier data.

\begin{table}[htbp]
\caption{The Evaluation Panel}
\label{tab:app_panel}
{\small This table presents the number of firm-month observations in the evaluation panel by multiple, and in the held-out fold on which results are scored. The full panel contains every firm-month from January 2010 through December 2025 with a valid multiple, financial firms excluded, before any restriction to the held-out firms of Section~\ref{app:folds}. Each firm-month is a distinct (month, \texttt{permno}) pair. The scored counts are those of Table~\ref{tab:accuracy}, Panel C.\par}
\vspace{6pt}
\centering
\small
\begin{tabular}{lrrrr}
\toprule
 & \multicolumn{2}{c}{Full panel} & \multicolumn{2}{c}{Scored (fold 0)} \\
\cmidrule(lr){2-3}\cmidrule(lr){4-5}
Multiple & Observations & Months & Firm-months & Firms \\
\midrule
P/B       & 601,533 & 192 & 117,668 & 1,364 \\
P/E       & 340,079 & 192 &  67,486 &   914 \\
P/S       & 562,193 & 192 & 109,639 & 1,226 \\
EV/EBITDA & 412,471 & 192 &  80,862 &   926 \\
Any multiple & & & 124,657 & 1,392 \\
\bottomrule
\end{tabular}
\end{table}

\subsubsection{Sample restrictions}
\label{app:restrictions}

The panel applies the following restrictions, identically for every method. Only ordinary common stock is retained: CRSP share codes 10, 11 and 12, which excludes American depositary receipts, units and funds. Financial firms are excluded: a firm-month is financial when its Compustat or CRSP SIC code lies in 6000 to 6999, and such firm-months are neither valued, used as comps, nor scored, because book equity, earnings and enterprise value have a different meaning for banks and insurers. Company-level market capitalization, the strict four-quarter denominators, the currency conversion, the filing-date availability rule with its four-month floor, and the exclusion of ambiguous company-quarters are applied as described in Section~\ref{app:data}.

\subsubsection{Firm folds and the held-out sample}
\label{app:folds}

Firms are assigned to one of five folds by a fixed hash, so that a model is never evaluated on firms it was trained on. A firm is a linked-firm group: every Compustat firm identifier and every CRSP security identifier that the CCM link table joins is placed in one group, so relinks and multiple share classes keep a firm's entire history in a single fold. The fold of a group is the remainder, modulo five, of the SHA-256 hash of a fixed salt concatenated with the group's lowest Compustat identifier. The assignment is arbitrary but frozen.

A run holds out one fold. The firms of the held-out fold are excluded from training, which includes the computation of the winsorization and standardization statistics, the penalty and early-stopping choices, and any other statistic estimated from the training sample. They stay eligible as comps, since a comp's observed multiple is public information and an analyst valuing a firm would draw on all other firms, and they are the firms on which the run is scored. The results in this paper hold out fold 0, which contains one fifth of firms and is also the fold on which specifications were selected (Section~\ref{app:selection}). We report results for this one held-out fold.

\subsubsection{The fallback}
\label{app:fallback}

Where a method produces no prediction for a panel firm-month, the row is filled with the industry-median baseline of Section~\ref{subsec:baselines}: the median log multiple of the other firms in the same GICS industry (level 3) in that month, excluding the firm itself. If the firm has no GICS code, or its cell contains fewer than five other firms, the fill falls to a NAICS ladder: the median of the other firms in the same three-digit NAICS industry; if that cell contains fewer than five other firms, the two-digit NAICS cell; and if that also has fewer than five, the whole month's cross-section. The fill is computed on raw log multiples, without winsorization, and it is the same for every method, so that every method is scored on the same firm-months. About 99 percent of held-out firm-months are filled from their own GICS industry-month cell (98.9 to 99.7 percent, depending on the multiple); the rest use the NAICS ladder. This keeps every method on the same target rows, but it does not make abstention incapable of changing a score: on a row where the industry median is closer to the truth than the method's own estimate would have been, abstaining helps, and on other rows it hurts. Filled-panel accuracy and own-row accuracy are therefore both reported (Section~\ref{app:metrics}). The fill is itself a valuation rule with a positive $R^2$ and a reference point of the exercise; it is not an $R^2$ of zero. The first row of the main table, the industry median, is this same fill applied to every firm-month.

\subsection{Performance Metrics}
\label{app:metrics}

\paragraph{Within-date $R^2$.} The headline statistic is the time-series mean of the monthly cross-sectional $R^2$ (the Fama-MacBeth average). For month $t$, with $\mathcal{I}_t$ the set of held-out firms with a valid multiple,
\begin{equation}
R^2_t \;=\; 1-\frac{\sum_{i\in\mathcal{I}_t}\left(y_{it}-\hat{y}_{it}\right)^2}{\sum_{i\in\mathcal{I}_t}\left(y_{it}-\bar{y}_{t}\right)^2},
\qquad
\bar R^2 \;=\; \frac{1}{T}\sum_{t=1}^{T}R^2_t,
\label{eq:app_r2}
\end{equation}
where $\bar{y}_t$ is the cross-sectional mean of the log multiple in month $t$ and $T=192$. The predictions are not demeaned, so a method that misses a month's overall level is penalized. The $R^2$ values are computed on the filled panel (Section~\ref{app:fallback}), so every method is scored on the same firm-months. The panel-wide version, which pools the sums of squares across months before dividing, differs from Equation~\eqref{eq:app_r2} by up to about 0.005.

\paragraph{Inference.} The monthly gap $R^2_{t}(\text{\textsc{Forma-Comps}})-R^2_{t}(\text{method})$ is averaged over months, and its $t$-statistic uses a Newey-West \citep{newey1987simple} standard error with six lags, which allows for the strong autocorrelation of monthly scores. Table~\ref{tab:accuracy} reports this test of each method against \textsc{Forma-Comps}.

\paragraph{Own-rows $R^2$, coverage and valuation error.} The same $R^2$ computed only on the rows the method values itself, with no fallback, is reported next to coverage, the share of panel rows the method values itself, so that a method that is accurate but narrow can be distinguished from one that is broad but mediocre. Because predictions and outcomes are in logs, the proportional valuation error of an observation is $\exp(\hat{y}_{it}-y_{it})-1$; the tables report the median of its absolute value. For EV/EBITDA this is an error in enterprise value in Table~\ref{tab:accuracy}, and an error in the implied equity value in Table~\ref{tab:choices}, where the choice of multiple is compared.

\subsection{The Comparables Estimator}
\label{app:estimator}

\subsubsection{The procedure grid}
\label{app:grid}

Every method that selects a fixed number of comps by a similarity measure (the learned methods, TNIC and ETNIC, Bhojraj--Lee, and the industry-plus-characteristic rows) is run on the same grid of twenty procedures, except the industry-plus-characteristic rows, which use one industry level (below). The other exceptions are the industry median and the industry mean, which use the whole eligible industry cell, so that $K$ does not vary, and the direct valuation of Section~\ref{app:gl}, which has no comps. The grid is: $K\in\{2,5,10,20\}$ nearest comps crossed with five industry restrictions (none, same GICS sector, same GICS industry group, same GICS industry, same GICS sub-industry). The comps are weighted equally in every reported row; Table~\ref{tab:choices} compares, for the unrestricted $K=20$ comparables only, weights proportional to the inverse squared distance, the median, and a mean that trims the two highest and two lowest multiples. The restriction is a restriction: comps come only from the firm's own industry at the stated level, the number of comps $K$ is a cap, so a firm with fewer than $K$ same-industry comps averages over the comps it has, and a firm with none is not valued by that procedure and takes the fallback. A restricted procedure therefore does not predict every panel row, and the coverage statistic and the fallback make sure that predicting less cannot make a procedure look better. The firm's own multiple never enters its own prediction under any procedure.

For each method and each multiple, the procedure reported is the one with the highest $R^2$ on the selection fold. For the methods that mimic an analyst's choice of comps from within the firm's industry (the industry mean and the industry-plus rows of Section~\ref{app:conventional}), the industry level is fixed at the GICS industry (level 3) and only $K$ is chosen, so that a row meant to represent the analyst heuristic never selects an unrestricted comp set, and the industry definition is not itself chosen on the selection fold; the grid of $K$ values is unchanged. Distances are squared Euclidean distances computed directly from coordinate differences.\footnote{The common shortcut expands $\lVert x-y\rVert^2$ as $\lVert x\rVert^2+\lVert y\rVert^2-2x'y$, which cancels catastrophically when the true distance is near zero, the regime in which nearest-neighbor selection operates. In a one-dimensional similarity space it returned a distance of exactly zero for 19.65 percent of rows with distinct positions, and even in 128 dimensions it changed the nearest neighbors for 0.06 to 0.31 percent of rows.}
\subsubsection{Similarity spaces}
\label{app:spaces}

The methods differ in the space in which similarity is measured. For the text-based methods the relation is a published similarity score, in which a higher value means a closer comp, so comps are ranked from the highest score down (Section~\ref{app:tnic}). For the fitted-value methods (ridge, the neural network, gradient boosting) a single model supplies a scalar: a firm is represented by the log multiple that the fitted model implies for it, and two firms are comparable when the model expects them to trade at the same multiple. For \textsc{Forma-Comps}, a single model supplies a sixteen-dimensional representation for each multiple (Section~\ref{app:formacomps}). A fitted-value method asks what each firm should trade at and treats agreement in that prediction as similarity, whereas a multidimensional space places two firms close together only if they are close on every learned dimension, which allows firms to be similar for reasons that differ across pairs. The headline rows for the neural network and \textsc{Forma-Comps} combine five seeds, which changes the geometry of their spaces and is described with the ensemble rule in Section~\ref{app:ensemble}.

\subsection{Practitioner and Literature Comparables}
\label{app:baselines}

\subsubsection{Industry median and conventional comparables}
\label{app:conventional}

The industry median is the leave-one-out median log multiple of the firm's GICS industry (level 3) in the month; for a firm with no GICS code, or a cell with fewer than five other firms, it falls to the fallback of Section~\ref{app:fallback} (three-digit NAICS, two-digit NAICS, then the whole cross-section). The remaining conventional baselines follow textbook comps selection, each restricted to the firm's own industry. The industry mean uses every other firm in the firm's GICS industry-month cell, with the leave-one-out mean computed directly. The industry-plus-size, industry-plus-profitability and industry-plus-sales-growth methods choose the $K$ firms in the industry that are closest on a single characteristic. Size is the logarithm of total assets. Profitability is the trailing four-quarter return on equity for P/B and P/E, and the trailing four-quarter EBITDA margin for P/S and EV/EBITDA, matching the characteristic to the numerator and denominator of the multiple. Growth is the logarithm of the ratio of trailing four-quarter sales to trailing four-quarter sales one year earlier. A firm without the characteristic neither receives comps nor serves as one. These methods require no estimation. The industry mean and the industry-plus rows use the GICS industry (level 3) only: the industry-plus rows run the grid of Section~\ref{app:grid} at that one level, so that the only choice is $K$ and every comp shares the firm's industry (a same-industry share of 100 percent).

\subsubsection{Text-based comps: TNIC and ETNIC}
\label{app:tnic}

The Hoberg-Phillips Text-based Network Industry Classification (TNIC) scores the similarity of every pair of firms by the cosine of vectors of product words in the business descriptions of their 10-K filings \citep{hoberg2016text}. The embeddings-based variant (ETNIC) scores a boilerplate-purged cosine of 300-dimensional document vectors of each 10-K's business description, with the vector model trained separately for each year on that year's filings only, which \citet{hoberg2025scope} note keeps it free of look-ahead. We use the complete networks (TNIC-All and ETNIC-All) rather than the thresholded variants, because the threshold embeds the authors' own definition of a comparables set and would appear in our results as reduced coverage. Three implementation points bear on comparability. First, the scores are the relation itself, so comps are ranked by score (highest similarity first) and there is no space in which a nearest-neighbor search is run. Second, a valuation month in calendar year $Y$ reads the network for year $Y-1$, because the scores labelled year $Y$ are built from 10-K filings made into year $Y+1$; the single exception is 2025, which reads year 2023 because the 2024 release was not available. Third, a pair that does not appear in the published file is treated as missing and never as a zero similarity. TNIC-All is the complete network, so about half of the retained pairs are genuine zeros, meaning unrelated product-market text, but a firm that the file does not cover has no scores at all and takes the fallback instead of drawing comps from a block of ties. The text-based methods draw comps from every firm with a valid multiple that the year's file covers, and are not restricted to firms for which \textsc{Forma} features exist. This is the right default for a competitor, but it means that a gap between a text-based method and a learned method combines a better relation with a wider pool.

\subsubsection{Warranted multiples: Bhojraj and Lee}
\label{app:bl}

The warranted-multiple method of \citet{bhojraj2002my} values a firm by regressing multiples on fundamentals and selecting as comps the firms with the closest fitted (warranted) multiples. The implementation follows the definitions in the paper's appendix, with \citet{bhojraj2003international} for P/E. Each June, the level of the multiple is regressed by ordinary least squares on the following variables: leave-one-out two-digit SIC harmonic-mean industry anchors (industry EV/S and industry P/B in both the EV/S form, which serves P/S and EV/EBITDA, and the P/B form; industry P/E alone in the P/E form), the industry-adjusted operating margin and its interaction with a loss indicator, industry-adjusted I/B/E/S long-term growth, the ratio of long-term debt to stockholders' equity, return on net operating assets (EV/S form) or return on equity (P/B form), and R\&D to sales. The estimation sample is training-fold firms that have an analyst growth forecast at most twelve months old, are not American depositary receipts, have a share price of at least three dollars and sales of at least one hundred million dollars, and have positive common equity. The industry anchors and medians are computed on that sample. Trimming at the first and ninety-ninth percentiles differs by multiple, with every cutoff computed on the untrimmed sample (Table~\ref{tab:app_bl}). A month's warranted multiple uses the coefficients of the latest June before it. Comps are the firms with the closest warranted multiples, on the twenty-procedure grid.

Because only part of the panel has analyst coverage, two versions are reported. The version in the main table imputes growth for firms without analyst coverage with a local cross-sectional imputation on \textsc{Forma}'s tabular features, and uses the imputed value only for the firm's own warranted multiple, since growth is adjusted against covered firms' industry median and imputed values never enter the June regressions. The faithful replication uses actual analyst growth only, so uncovered firms take the fallback, and is quoted in the notes to the main table.

\begin{table}[htbp]
\caption{Warranted-Multiple Specifications by Multiple}
\label{tab:app_bl}
{\small This table presents the regressors and trimming of the Bhojraj--Lee replication for each multiple. The EV/S specification serves both P/S and EV/EBITDA. Industry-adjusted variables are measured relative to the two-digit SIC industry median, computed on the estimation sample. Every cutoff is computed on the untrimmed estimation sample. The P/E specification trims fewer variables and keeps only positive earnings, so its estimation sample differs from the other forms'. Loss firms are kept except for P/E.\par}
\vspace{6pt}
\centering
\small
\begin{tabular}{lp{2.4cm}p{4.5cm}p{4.5cm}}
\toprule
Multiple served & Specification & Regressors (besides the industry anchors) & Variables trimmed at 1\%/99\% \\
\midrule
P/S, EV/EBITDA & EV/S form & Adjusted operating margin and its loss interaction, adjusted growth, leverage, RNOA, R\&D/sales & The multiple, EV/S, P/B, RNOA, leverage, adjusted margin, adjusted growth \\
P/B            & P/B form  & As EV/S form, with ROE in place of RNOA & P/B, EV/S, leverage, adjusted margin, adjusted growth \\
P/E            & P/E form (Bhojraj, Lee and Ng) & Adjusted growth, leverage, R\&D/sales, with the P/E anchor only & P/E, leverage, adjusted growth \\
\bottomrule
\end{tabular}
\end{table}

\subsubsection{Direct valuation by gradient boosting: Geertsema and Lu}
\label{app:gl}

\citet{geertsema2023relative} value each firm directly with a gradient-boosted tree ensemble (LightGBM) rather than through comps. Each month, the model is fitted on that month's cross-section by a five-block rotation: of the five blocks of firms, three are used for fitting, one for early stopping, and one is valued; the rotation is run over training-fold firms, and held-out firms receive the mean of the five boosters. The replication uses the authors' own default hyperparameters and stopping rule (root mean squared error and mean absolute percentage error, patience of ten rounds, at most 10,000 rounds, a random validation block, and the industry code as a categorical input), with their 97 firm characteristics: 52 ratios from the WRDS Financial Ratios Suite, 39 accounting anomalies built on the definitions of their Table A.1, four size variables, a 60-month CAPM beta, and the Fama-French 49-industry code. We do not reproduce their size filter, sample period, or multiples. This method is a direct valuation and not an average over comparables, and it is marked with a dagger in the tables. It is also an exception to the training discipline of the learned methods of Section~\ref{app:recipe}: each month's model is fitted on that same month's cross-section of other firms' multiples, and not on a window of earlier data.

\subsection{Machine Learning on Complete Financials}
\label{app:learned}

\subsubsection{The common recipe}
\label{app:recipe}

The four learned methods (ridge regression, the neural network, gradient boosting, and \textsc{Forma-Comps}) share an estimation schedule and a comps-based valuation framework, and they differ in the ways listed at the end of this subsection, so the comparison among them is not a pure comparison of function classes. Each is retrained every December on a rolling window of the previous 40 quarters (ten years) and is used to value firms in the following twelve months, with the first fit in December 2009 so that the first prediction is the panel's first month. All are trained only on training-fold firms. The neural network, gradient boosting and \textsc{Forma-Comps} are trained to predict a single market-capitalization label, the logarithm of market capitalization divided by a size normalizer, and not each multiple separately (ridge regression is the exception, Section~\ref{app:ridge}). The label is built exactly as a multiple is (same availability rule, winsorized and standardized within calendar quarter), with the normalizer being the sum of the absolute values of total liabilities and stockholders' equity, falling back to total assets when either is missing. Market capitalization is the object an investor ultimately wants to explain, and a model trained to predict it once can supply the similarity measure for all four multiples. From the fitted value, each multiple's similarity key is the log multiple that the fitted market capitalization implies: the standardization is undone using the last training quarter's statistics (so no look-ahead), the log normalizer is added back, and the log of the multiple's own denominator is subtracted; for EV/EBITDA, net debt is added to the fitted market capitalization before taking logs, and a fitted enterprise value at or below zero is floored at a millionth of the fitted market capitalization so that such a firm ranks as the cheapest rather than dropping out. Comps are the firms with the closest keys, and the prediction is Equation~\eqref{eq:app_knn} on the twenty-procedure grid. Because every learned method supplies only the key and not the prediction, a firm's predicted multiple is always an average of observed market prices.

The models are trained for a fixed number of epochs, with no validation-based early stopping on the neural networks. A validation set drawn at random across rows would place near-copies of the same firm-quarter on both sides (a quarter's accounting data serve several consecutive months), and so would overstate out-of-sample fit. Where a validation period is needed, to choose a ridge penalty or the number of trees, it is the final twelve months of the training window. For gradient boosting, the fit used for stopping also excludes any row whose quarterly feature row a validation month reads, so the two sets are disjoint by feature row; the ridge penalty is chosen on the month split alone.

The remaining differences among the four methods are as follows. Ridge regression fits each multiple separately. The neural network enters the 48 industry groups as indicator variables, whereas gradient boosting enters them as a single categorical feature. The ridge penalty, the number of boosting rounds and the neural network's fixed training schedule are determined by different rules, and only the neural network and \textsc{Forma-Comps} are seed ensembles. \textsc{Forma-Comps} differs from the other three in its input representation (accounting tuples instead of a fixed feature vector), its objective (a joint accounting and valuation loss plus a pair-loss term), and the dimension of its similarity space. The neural network and gradient boosting are the closest pair, and differ chiefly in function class and tuning.

\subsubsection{\textsc{Forma-Comps}}
\label{app:formacomps}

\textsc{Forma-Comps} is the headline method. It combines the set-transformer representation of financial statements of \citet{johnson2026long} with a comps layer trained for relative valuation. Only its configuration, not its weights, is taken from the \textsc{Forma} forecasting model: the model is trained from random initial values on the first December's 40-quarter window and, each later December, from the previous December's weights.

\paragraph{Input representation.} Firm $i$ in fiscal quarter $t$ is represented by the unordered set of its observed accounting tuples, $\mathcal{S}_{it}=\{(a,q,x_{iaq})\}$, where $a$ indexes one of the 78 financial statement items of Table~\ref{tab:app_items} or the size scale $s_{it}$ itself (at $q=0$ only), $q\in\{-11,\dots,0\}$ indexes the quarter relative to $t$ (the twelve most recent quarters), and $x_{iaq}$ is the normalized value. A tuple for an unreported item is simply absent, so a firm with a short history has fewer tuples and nothing is imputed. To make values comparable across firms of different size, each raw value $v_{iaq}$ is divided by the firm's size scale at the center quarter, then compressed and standardized item by item:
\begin{align}
s_{it} &= |\mathrm{Liabilities}_{it}| + |\mathrm{Equity}_{it}| \quad (\text{or } |\mathrm{Assets}_{it}| \text{ if either is missing}), \label{eq:app_scale}\\
x_{iaq} &= \mathrm{clamp}_{[-6,\,6]}\!\left(\frac{\operatorname{arcsinh}\!\big(k_a\, v_{iaq}/s_{it}\big)-\mu_{a,t}}{\sigma_{a,t}}\right). \label{eq:app_asinh}
\end{align}
The inverse hyperbolic sine behaves like a logarithm for large values and is linear near zero, so it compresses the heavy tails of accounting data without discarding sign; the item-specific scalar $k_a>0$ is the one \citet{johnson2026long} choose, on data from 1971 to 2001, so that the transformed values have kurtosis as close to three as possible, and $(\mu_{a,t},\sigma_{a,t})$ are the item's cross-sectional location and scale: $\mu_{a,t}$ is the mean of the transformed values and $\sigma_{a,t}$ the standard deviation of the transformed current and two-year-earlier values, both scaled by the year-earlier size, each averaged over the four quarters ending at the center quarter and computed over all firms in the \textsc{Forma} sample. The scale tuple itself enters as $\operatorname{arcsinh}(k_a s_{it})$, undivided. The firm's Fama-French 48-industry code enters as one additional input node; the no-industry ablation omits it. No price, share count or market value enters the input set, which is what allows the model to value a firm that has no market price of its own. One further token, for the firm's market capitalization in the valuation month, is appended at $q=0$ and is always masked: a placeholder whose final representation $h_{it}\in\mathbb{R}^{128}$ the model uses to say what the firm should be worth.

\paragraph{Architecture.} Each tuple is mapped to a 128-dimensional initial state as the sum of a learned embedding of the item, a sinusoidal encoding of the quarter, and the value times a learned direction (for a masked value, a learned mask embedding replaces the last term). The states pass through four pre-norm transformer encoder blocks, each with four attention heads, a feed-forward width of 512 and dropout of 0.20. A transformer lets every tuple attend to every other, so the model can learn, for example, that an item matters differently depending on the firm's profitability or on the other entries in the same quarter. The model has no temporal or same-account attention bias. The \textsc{Forma} architecture can in addition enforce accounting identities (for example, assets equal liabilities plus equity) through a graph layer; as in \textsc{Forma}'s reported configuration, that layer is not used and the model consists of the transformer blocks alone. The accounting identities then matter only through the masking scheme below, in which an \textit{identity group} is a set of items linked by an accounting identity, so that hiding one member of a group in isolation would leave it recoverable by arithmetic. Two small projection networks applied to each token output a predicted mean $\hat\mu$ and variance $\hat\sigma^{2}$.

\paragraph{The implied key.} The prediction at the market-capitalization token, $\hat z^{\mathrm{mcap}}_{it}$, is in standardized units. Undoing the standardization with the mean $\mu^{\mathrm{mcap}}$ and standard deviation $\sigma^{\mathrm{mcap}}$ of the last training quarter (so no later information enters) and adding back the log size scale gives the model's implied log market capitalization,
\begin{equation}
\widehat{\log \mathrm{ME}}_{it} \;=\; \mu^{\mathrm{mcap}} + \sigma^{\mathrm{mcap}}\,\hat z^{\mathrm{mcap}}_{it} + \log s_{it}.
\label{eq:app_mcap}
\end{equation}
For multiple $r$ with denominator $D_{r,it}$, the implied log multiple is
\begin{equation}
k_{r,it} \;=\; \log \widehat{N}_{r,it} - \log D_{r,it},
\qquad
\widehat{N}_{r,it}=\begin{cases}\exp\big(\widehat{\log \mathrm{ME}}_{it}\big) & \text{P/B, P/E, P/S},\\[2pt] \exp\big(\widehat{\log \mathrm{ME}}_{it}\big)+\mathrm{NetDebt}_{it} & \text{EV/EBITDA},\end{cases}
\label{eq:app_key}
\end{equation}
with $\widehat{N}_{r,it}$ for EV/EBITDA floored at $10^{-6}\exp(\widehat{\log \mathrm{ME}}_{it})$ so that a firm whose implied enterprise value is not positive ranks as the cheapest and does not drop out. The key is then standardized with the multiple's statistics from the last training quarter, $\tilde k_{r,it}=(k_{r,it}-\mu_{r})/\sigma_{r}$. In training, the same expressions use the training-fold statistics of the sample's own quarter.

\paragraph{The comps layer and the pair loss.} For each multiple $r$, a small network $g_r$ maps the market-capitalization token's state and the multiple's key to a 16-dimensional representation, $z_{r,it}=g_r\big([h_{it},\tilde k_{r,it}]\big)\in\mathbb{R}^{16}$ (a multi-layer perceptron, $129\to64\to16$, with dropout of 0.20). It is trained together with the rest of the model, on pairs of firms $(i,j)$ observed in the same month, so that squared distance in the representation matches the squared difference in standardized log multiples $\tilde y_{r}$:
\begin{equation}
\mathcal{L}^{\mathrm{pair}}_r \;=\; \frac{1}{|\mathcal{P}_r|}\sum_{(i,j)\in\mathcal{P}_r}\Big(\lVert z_{r,it}-z_{r,jt}\rVert^{2}-(\tilde y_{r,it}-\tilde y_{r,jt})^{2}\Big)^{2},
\label{eq:app_siamese}
\end{equation}
where $\mathcal{P}_r$ is the set of valid same-month pairs in the batch for multiple $r$; the body's $\mathcal{P}$ is its population analogue. Pairs are formed within a month because valuation levels move over time, so cross-month pairs would confuse market-wide variation with cross-sectional similarity. Each batch contains four months. At prediction time, the comps of firm $i$ for multiple $r$ are the eligible firms with the smallest $\lVert z_{r,it}-z_{r,jt}\rVert^{2}$, and the prediction is Equation~\eqref{eq:app_knn}. The four observed multiples therefore supervise the model directly through the pair losses, while the market-capitalization token supplies the key $\tilde k_{r,it}$ that enters the head.

\paragraph{The training objective.} The full objective is
\begin{equation}
\mathcal{L} \;=\; \mathcal{L}^{\mathrm{mask}} + \gamma\sum_{r=1}^{4}\mathcal{L}^{\mathrm{pair}}_r,
\label{eq:app_total}
\end{equation}
where $\mathcal{L}^{\mathrm{mask}}$ is \textsc{Forma}'s pooled $\beta$-weighted Gaussian negative log-likelihood over every hidden value $m\in\mathcal{M}$ in the batch, the market-capitalization token being one more always-hidden value:
\begin{equation}
\mathcal{L}^{\mathrm{mask}} \;=\; \frac{1}{|\mathcal{M}|}\sum_{m\in\mathcal{M}} \operatorname{sg}\!\big(\hat\sigma_m^{2\beta}\big)\left[\frac{(x_m-\hat\mu_m)^{2}}{2\hat\sigma_m^{2}}+\tfrac12\log\hat\sigma_m^{2}\right],
\qquad \beta=\tfrac12,
\label{eq:app_betanll}
\end{equation}
and $\operatorname{sg}(\cdot)$ is the stop-gradient operator \citep{seitzer2022pitfalls}. A Gaussian likelihood lets the model report an uncertainty alongside each prediction and already down-weights observations with a large $\hat\sigma$, since the squared error enters with weight $1/\hat\sigma^{2}$. The $\beta$ correction attenuates that down-weighting; at $\beta=\tfrac12$ the weight is $1/\hat\sigma$, so hard-to-predict observations are discounted less. Because one average is taken over all hidden values, the relative weight of the accounting and valuation targets is set by how many values of each appear in a batch, not by a tuning parameter. \textsc{Forma}'s masking is on: in each sample, each complete instance of an accounting identity in the firm's window (all of its terms reported) is selected with probability 0.10 and a uniformly drawn number of its terms, at least two, is hidden; each value of an item that enters no such identity is hidden independently with probability 0.05, so that the model learns to infer a missing item from the rest of the statement.

The weight is $\gamma=\gamma_0=0.0037$, where $\gamma_0$ is the value that equates $\gamma_0\sum_r\mathcal{L}^{\mathrm{pair}}_r$ with $\mathcal{L}^{\mathrm{mask}}$ at initialization, measured over the first 50 batches of the first December. We chose $\gamma=\gamma_0$ over $0$, $\gamma_0/3$ and $3\gamma_0$ on the selection fold. 

\paragraph{Optimization.} The model is trained with AdamW (learning rate $10^{-4}$, weight decay 0.1, gradient clipping at 1.0), a batch size of 32 firm-month windows (eight firms from each of four months), and mixed bf16 precision on a GPU. The comps layer has its own optimizer settings (learning rate $10^{-3}$, no weight decay). The first December is trained for four epochs; each later December resumes from the previous December's checkpoint and trains for two (a warm start, so successive years' models are not independent fits). Each ensemble member is trained from scratch with its own random seed (Section~\ref{app:ensemble}).

\subsubsection{Ridge regression}
\label{app:ridge}

Ridge regression is the linear counterpart of the neural network and the closest analogue of the warranted multiple. The standardized log multiple is regressed on \textsc{Forma}'s tabular features (937 variables: for each of the 78 items, its normalized level in each of the latest four quarters and its year-over-year change in each of the latest eight, which together span the twelve quarters \textsc{Forma-Comps} sees, plus the size scale) and the 48 Fama-French industry indicators, with an $\ell_2$ penalty. The ridge is refitted each December on the 40-quarter window. The penalty is chosen from a half-decade grid of fifteen values from 1 to $10^{7}$ by the $R^2$ on the final twelve months of the window, and the model is then refitted on the whole window at the chosen penalty. Comps are the firms with the closest fitted values. Missing features are imputed within each quarter's cross-section by the factor-based method of \citet{bryzgalova2022missing}, as in \citet{johnson2026long}. In this method each multiple has its own regression on its own standardized log multiple, whereas the other learned methods use the single market-capitalization label.
\subsubsection{Neural network}
\label{app:mlp}

The neural network control is a feed-forward network on exactly the same inputs as the ridge regression (937 tabular features plus 48 industry indicators, 985 inputs). It has three hidden layers of 256, 128 and 64 units, each consisting of a linear map, batch normalization (which rescales each layer's activations within a batch to stabilize training), a rectified linear unit nonlinearity (the function $\max(0,x)$, which lets the network represent interactions such as leverage mattering only for profitable firms), and dropout of 20 percent (randomly zeroing a fifth of the units in each training step, a regularizer that reduces overfitting). A final linear layer outputs the single fitted market-capitalization label. The network is trained to minimize mean squared error with the Adam optimizer at a learning rate of $10^{-3}$ and a batch size of 1,024, for 20 epochs, which are our default training settings. There is no early stopping.

\subsubsection{Gradient boosting}
\label{app:gbm}

The gradient-boosting comparison keeps the market-capitalization label and the comps-averaging estimator but replaces the neural network with a boosted tree ensemble (LightGBM, at the library's default hyperparameters), so that only the function class differs. A single ensemble is fitted each December on the 40-quarter window to the market-capitalization label, using the same 937 statement features plus the industry code as one categorical feature. The number of trees is chosen inside each window, as for ridge: the model is fitted on all but the final twelve months, early stopping is applied on those twelve months, and the model is refitted on the whole window with the chosen number of trees. Stopping uses root mean squared error alone, with a patience of 100 rounds and at most 10,000 rounds. The patience was chosen between 10 and 100 on the selection fold. Stopping on root mean squared error alone follows because the boosters minimize squared error, so it is the loss actually being minimized. The gradient-boosting model also differs from the neural network in how it encodes industry (one categorical feature against 48 indicators). The Geertsema--Lu replication keeps the authors' own stopping rule, so the two gradient-boosting rows differ in design and tuning and not only in features.

\subsection{Seed Ensembles}
\label{app:ensemble}

Neural networks are trained from random initializations and their fits therefore vary from run to run. The two methods with random initializations, \textsc{Forma-Comps} and the neural network control, are reported as five-seed ensembles. The combination rule was fixed after the single-seed scores on the selection fold were known and before any ensemble score was computed. Gradient boosting and ridge are deterministic and have no seeds.

An ensemble of regression forecasts is usually the average of the forecasts. That cannot be done here without changing the estimator, because an average of five comps averages is an average over up to $5K$ distinct firms with unequal weights, so it is no longer an equal-weighted average of $K$ comps. Whether the extra comps help accuracy is an empirical question. The rule instead averages the \textit{distances} so that the ensemble is still an exact nearest-neighbor method. For each month $t$, multiple $r$ and seed $s=1,\dots,5$, let $D_s(i,j)$ be the squared distance between the representations of firms $i$ and $j$ under seed $s$ (the 16-dimensional head output for \textsc{Forma-Comps}, the one-dimensional implied log multiple for the neural network). Different seeds produce representations on arbitrary scales, so each seed's distances are divided by their mean over all pairs of distinct firms that the seed serves in the month, $m_s$, computed on the whole cross-section before any industry restriction. The ensemble distance is
\begin{equation}
\bar D(i,j) \;=\; \frac{1}{5}\sum_{s=1}^{5}\frac{D_s(i,j)}{m_s},
\label{eq:app_ensdist}
\end{equation}
which is the squared Euclidean distance in the concatenation of the five rescaled representations. The geometry of the headline comparison follows from this: the \textsc{Forma-Comps} ensemble selects comps in an eighty-dimensional space formed from five sixteen-dimensional representations, and the neural-network ensemble selects comps in a five-dimensional space formed from five scalar fitted multiples, so the headline neural-network row does not select comps by a single fitted number. The comps are the $K$ nearest firms under $\bar D$ on the usual twenty-procedure grid, with self-exclusion and industry restriction unchanged, and the prediction remains the equal-weighted average of $K$ observed multiples. All five seeds serve the same firm-months, because they use the same data and training windows.

The five seeds correspond to the five-seed mixture of the original \textsc{Forma} model. The four additional members of each ensemble differ from the base model only in the random seed.

\subsection{Ablation: Removing the Industry Input}
\label{app:noind}

To separate what the learned methods extract from financial statements from what they extract from industry membership, each learned method is retrained without any industry input. Ridge and the neural network drop the 48 industry indicators (the inputs fall from 985 to 937), gradient boosting drops its industry categorical, and \textsc{Forma-Comps} drops the industry node. Everything else, including the label, the window, the seed values and the procedure grid, is unchanged (without the industry node, the same seed gives \textsc{Forma-Comps} a different random initialization), and the no-industry ensembles of \textsc{Forma-Comps} and the neural network are built by the same rule. The ablation does not remove industry from the comp-set restriction, which is a separate choice of procedure (the industry-restricted procedures of Section~\ref{app:grid}) and is reported separately.

\subsection{Language-Model Comparables}
\label{app:llm}

The language-model exercise of Figure~\ref{fig:llm} replaces the similarity measure by a model's own judgment and keeps the rest of the estimator. Four models are asked: Claude Opus 5.5, Claude Fable 5.2, GPT-6 Astra and GPT-6.1 Sol. The sample is every firm-month of 2025 in the held-out fold of the evaluation panel (Section~\ref{app:folds}), for any of the four multiples, restricted to firms with the scale account present at the latest quarter and at least four quarters of statements in the \textsc{Forma} data. This leaves 8,444 firm-months of 751 firms. A model returned no parseable list for five blocks in all, and their 20 firm-months are dropped for every model and every method, so that all rows are scored on the same 8,424 firm-months (7,692 for P/B, 4,024 for P/E, 7,111 for P/S and 4,930 for EV/EBITDA).

\paragraph{The request.} Each model is asked once for each block of a firm's months that share the same latest usable quarter (Section~\ref{app:timing}), with the request dated at the block's first month-end, and its list is used in every month of the block, so that comparables are refreshed when a new quarter becomes available, as an analyst would refresh them. The model receives the firm's last twelve quarters of financial statements, rendered from the same accounting tuples as the input to \textsc{Forma-Comps}, together with the firm's Fama-French 48 industry and without its name, and is asked for forty U.S. public companies ranked from most to least comparable. The statements are in millions of dollars and show 73 of the 78 items of Table~\ref{tab:app_items}, omitting the five constructed aggregates other than gross profit, each labelled by its Compustat code with a one-line glossary. The prompt is identical for every model, and its instruction reads:
\begin{quote}\small
``You will see quarterly financial statements and an industry label for one company, as of the valuation date stated in the message. The company is private, so it has no market price. We want to value it with the trading multiples of comparable public companies on the valuation date: price-to-book, price-to-earnings, price-to-sales and EV/EBITDA. List the 40 US-listed public companies you would use as comparables, ranked from most to least comparable: the first entry is the most comparable and the last the least. Use only companies whose common stock traded on a major US exchange on the valuation date.''
\end{quote}
The instruction ends with the format of the list (ticker and company name). The requests set no temperature, use medium reasoning effort and allow 16,000 output tokens including reasoning.

\paragraph{Scoring.} The listed companies are mapped to Compustat firms by ticker and name, with a hand-audited override table applied first so that no company is mapped differently in different models; 97.4 to 98.1 percent of the roughly 113,000 companies each model lists map to a firm. For each firm-month and multiple, the list is walked in rank order, dropping a company that does not map, is the firm itself (another share class of the firm counts as the firm), repeats a firm, or has no valid multiple that month. The forecast is the mean of the winsorized log multiples (Section~\ref{app:target}) of the first $K$ remaining companies, as in Equation~\eqref{eq:app_knn}, with $K\in\{2,5,10,20\}$ chosen separately for each multiple on the scored sample itself, so that the language-model rows are if anything favored relative to rows with a procedure fixed on the selection fold. A firm-month with no usable company takes the fill of Section~\ref{app:fallback}. The comparison rows (\textsc{Forma-Comps}, gradient boosting, the neural network, ridge regression and the industry-plus rows) use the procedures of the main table and are scored on the same firm-months with the same fill.

\paragraph{Inference and recognition.} $R^2$ is the within-date average of Section~\ref{app:metrics}, over the twelve months of 2025. Twelve months cannot support the Newey-West test of the main table, so the differences from \textsc{Forma-Comps} carry 95 percent intervals from a firm bootstrap of 1,000 draws, which resamples firms and so keeps each firm's months and multiples together; they are not comparable to the stars of the main table. To measure recognition, each model is asked separately, once for each firm and from the same statements, for its three best guesses of the firm's name and ticker, with a probability for each; this request describes the firm as a public company. A firm counts as named when two automatic checks agree, that the top guess matches the Compustat name or ticker and that it maps through the mapping above to the firm's own identifier, or when a hand audit of the cases in which they disagree rules it a match.

\subsection{Hyperparameter Discipline}
\label{app:selection}

Table~\ref{tab:app_hyper} collects the hyperparameters of the four learned methods and states how each was determined. To limit specification search, \textsc{Forma-Comps} takes its transformer architecture, regularization, masking rates and optimizer settings from the configuration of the \textsc{Forma} forecasting model \citep{johnson2026long} (its weights are not reused), and its pair-loss weight is calibrated at initialization (Section~\ref{app:formacomps}). The ridge penalty and the number of boosting rounds are chosen inside each training window on its final twelve months, never on held-out firms. The combination rule of the seed ensembles was fixed after the single-seed scores on the selection fold were known and before any ensemble score was computed (Section~\ref{app:ensemble}).

Some choices were made on fold 0, the held-out fold on which the results are reported: the market-capitalization target and the loss design of \textsc{Forma-Comps}, the neural-network architecture, the gradient-boosting patience, the pair-loss weight, and, for each method and multiple, the reported procedure of the twenty. The reported comparisons are therefore on the specification-selection sample, and the Newey-West standard errors of Section~\ref{app:metrics} do not account for that selection.

\begin{table}[htbp]
\caption{Hyperparameters of the Learned Methods}
\label{tab:app_hyper}
{\small This table presents the settings of the four learned comparables methods. All use a 40-quarter rolling window, retrained each December starting in December 2009, trained on training-fold firms only, and the twenty-procedure grid of Section~\ref{app:grid}. The final column states how a setting was determined. All methods are trained on the market-capitalization label except ridge, which is fitted to each standardized log multiple.\par}
\vspace{6pt}
\centering
\small
\begin{tabular}{lp{6.6cm}p{4.2cm}}
\toprule
Method and setting & Value & Determined by \\
\midrule
\multicolumn{3}{l}{\textit{Ridge regression}} \\
Inputs                & 937 tabular features and 48 industry indicators & Convention \\
Penalty grid          & 15 values from 1 to $10^{7}$ (half-decade steps)  & Convention \\
Penalty selection     & $R^2$ on last 12 months of window                  & Within-window rule \\
\addlinespace[2pt]
\multicolumn{3}{l}{\textit{Neural network}} \\
Hidden layers         & 256, 128, 64 (batch norm, ReLU, dropout 0.2)       & Selection fold \\
Optimizer, epochs     & Adam, learning rate $10^{-3}$, batch 1,024, 20 epochs & Default settings \\
Label                 & Market capitalization over size normalizer         & Design; selection fold \\
\addlinespace[2pt]
\multicolumn{3}{l}{\textit{Gradient boosting}} \\
Learner               & LightGBM at default hyperparameters               & Convention \\
Stopping              & RMSE only, patience 100, at most 10,000 rounds    & Selection fold (10 against 100) \\
Validation window     & Last 12 months of the training window             & Within-window rule \\
\addlinespace[2pt]
\multicolumn{3}{l}{\textit{\textsc{Forma-Comps}}} \\
Architecture          & 4 layers, 4 heads, width 128, feed-forward 512, dropout 0.2 & \textsc{Forma} configuration \\
Loss                  & Gaussian NLL, $\beta=0.5$; pooled over hidden values & \textsc{Forma} configuration \\
Optimizer             & AdamW, learning rate $10^{-4}$, weight decay 0.1, clip 1.0 & \textsc{Forma} configuration \\
Batch, epochs         & 32; 4 (first year), 2 (warm start)               & \textsc{Forma} configuration; convention \\
Window                & 12 quarters, clamp $\pm 6$                         & \textsc{Forma} configuration \\
History masking       & 0.10 (identity group), 0.05 (ungrouped)           & \textsc{Forma} configuration \\
Comps layer      & 129 $\to$ 64 $\to$ 16, dropout 0.2, learning rate $10^{-3}$ & Design \\
Pair-loss weight        & $\gamma = 0.00370298$ (multiplier 1 on $\gamma_0$) & Calibration; selection fold \\
\bottomrule
\end{tabular}
\end{table}

\subsection{Reproducibility}
\label{app:repro}

Every result is generated from frozen raw data files and versioned code, and every method is scored from stored predictions on one evaluation sample, the final version described in Section~\ref{app:panel}, so that re-scoring never retrains a model.

\end{document}